\documentclass{grounding-template}
\input{compile_compat.tex}
\usepackage{amsmath,amssymb}
\usepackage{afterpage}
\usepackage{float}
\usepackage{needspace}
\setcitestyle{numbers,square,sort&compress}
\hypersetup{
  pdftitle={Skydive Duo: Bridge, Don't Swallow -- Differentiable Latent Bridging for Drift-Free Multimodality and Full-Duplex Speech},
  pdfauthor={Qize Yu, Ziteng Cui, Yue Chen, Hongming Chen, Yuran Wang, Haojun Zhang, Duyu Chen, Jiarui Lu, Wenxuan Song, Yan Qin, Minghua He, Zetian Song, Bowen Ping, Zeyu Zhu, Jade Yang, Xianming Liu, Haoang Li, Xiaofan Li, Ping Luo, Zijian Wang, Yi Zou, Shuchang Zhou},
}
\AtBeginDocument{%
  {\fontencoding{T1}\fontfamily{cmvtt}\selectfont}%
  \DeclareFontShape{T1}{cmvtt}{b}{n}{<->ssub*cmvtt/m/n}{}%
  \DeclareFontShape{T1}{cmvtt}{bx}{n}{<->ssub*cmvtt/m/n}{}%
  \DeclareFontShape{T1}{cmvtt}{b}{it}{<->ssub*cmvtt/m/it}{}%
  \DeclareFontShape{T1}{cmvtt}{bx}{it}{<->ssub*cmvtt/m/it}{}%
}
\makeatletter
\newcommand{\CompactContents}{%
  \small\setlength{\parskip}{0pt}%
  \renewcommand*\l@section[2]{\@dottedtocline{1}{0em}{1.6em}{\bfseries ##1}{##2}}%
  \renewcommand*\l@subsection[2]{\@dottedtocline{2}{1.6em}{2.5em}{##1}{##2}}%
  \renewcommand*\l@subsubsection[2]{\@dottedtocline{3}{4.1em}{3.3em}{##1}{##2}}%
}
\makeatother
\title{Skydive Duo: Bridge, Don't Swallow -- \\Differentiable Latent Bridging for Drift-Free Multimodality and Full-Duplex Speech}

\author[1,2,*]{Qize~Yu}
\author[1,*]{Ziteng~Cui}
\author[2,*]{Yue~Chen}
\author[3,*]{Hongming~Chen}
\author[5,*]{Yuran~Wang}
\author[1]{Duyu~Chen}
\author[1,4]{Jiarui~Lu}
\author[6]{Wenxuan~Song}
\author[6]{Yan~Qin}
\author[2]{Minghua~He}
\author[2]{Zetian~Song}
\author[7]{Bohan~Zhou}
\author[2]{Bowen~Ping}
\author[2]{Zeyu~Zhu}
\author[4]{Jade~Yang}
\author[1]{Xianming~Liu}
\author[6]{Haoang~Li}
\author[8]{Xiaofan~Li}
\author[3,\dagger]{Ping~Luo}
\author[1,\dagger]{Zijian~Wang}
\author[1,\dagger]{Yi~Zou}
\author[1,\dagger]{Shuchang~Zhou}

\affiliation[1]{XPeng Inc.}
\affiliation[2]{Peking University}
\affiliation[3]{The University of Hong Kong}
\affiliation[4]{Chinese Academy of Sciences}
\affiliation[5]{National University of Singapore}
\affiliation[6]{HKUST (GZ)}
\affiliation[7]{CUHK}
\affiliation[8]{Zhejiang University}
\contribution[*]{Equal contribution}
\contribution[\dagger]{Corresponding authors}
\titleteaser[\textbf{Skydive Duo.} Differentiable \texttt{CrossLink} bridges (\emph{center}) wire specialist organs onto frozen 27B/313B LLMs ($<1\%$ updated, zero drift) for \texttt{160 ms} dual-history full-duplex speech (\emph{left}, $-44.7\%$ trainable), beating text relays and \texttt{Chimera-130B} across nine benchmarks (\emph{right}).]{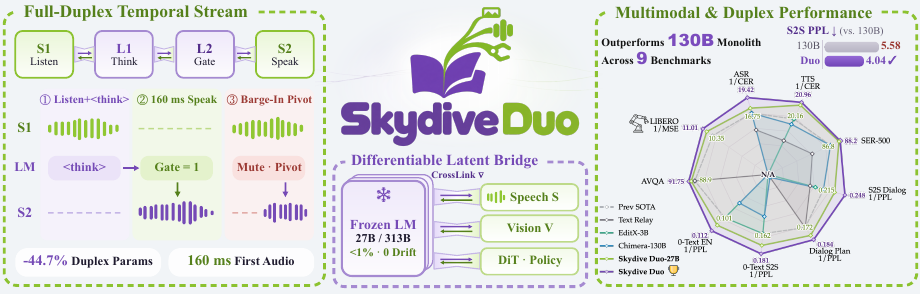}
\DeclareRobustCommand{\coverresourcelink}[1]{%
  \href{#1}{\textcolor{templatetitle}{\fontsize{8.8pt}{11pt}\selectfont\texttt{#1}}}}
\project{\coverresourcelink{https://skywalker-yqz.github.io/SkydiveDuo/}}
\code{\coverresourcelink{https://github.com/Skywalker-yqz/SkydiveDuo}}
\model{\coverresourcelink{https://huggingface.co/Skywalker0410/SkydiveDuo}}
\newtcolorbox{duoquestions}{
  enhanced, frame hidden, sharp corners, colback=blue!5,
  borderline west={2pt}{0pt}{blue!70!black},
  boxsep=0pt, left=8pt, right=8pt, top=6pt, bottom=4pt,
  before upper={\setlength{\parskip}{3pt}},
  before skip=7pt plus 2pt minus 1pt, after skip=10pt plus 2pt minus 2pt
}
\newtcolorbox{duonote}{
  enhanced jigsaw, colback=blue!5, colframe=blue!70!black,
  arc=5pt, boxrule=0.8pt, boxsep=5pt,
  left=2pt, right=2pt, top=2pt, bottom=2pt,
  drop shadow=gray!50!white,
  before skip=12pt plus 2pt minus 2pt, after skip=12pt plus 2pt minus 2pt
}

\abstract{Bridging modalities matters. It determines how a large language model (LLM) perceives, reasons over, and acts upon continuous sensory streams without sacrificing post-trained intelligence. Yet prevailing designs either force the LLM to swallow raw tokens via brute-force alignment that degrades reasoning, or chain frozen models through discrete text harnesses that strip paralinguistic cues, sever gradients, and enforce turn-by-turn waiting. Observing that frozen linear layers backpropagate exact input-activation gradients while concurrent listening and speaking share one linguistic-acoustic prior across separate causal histories, we introduce \textbf{Skydive Duo}, a \textbf{differentiable latent bridging} framework. Skydive Duo couples a frozen LLM with a lightweight speech tower via layer-wise low-rank additive projections, and reuses that single frozen LLM and shared speech tower across four state-isolated lockstep streams trained on natural two-track dialogues with non-destructive silence gating. Across frozen 27B and 313B Mixture-of-Experts (MoE) backbones, it updates under 1\% of parameters with zero text-path drift for \texttt{4.30x} real-time unified speech understanding and synthesis, while full-duplex weight symmetry cuts trainable parameters by 44.7\% and delivers \texttt{160 ms} first-audible responses. Even with listening-stream text emission shut off, where text relays fail, latent bridging answers unseen spoken queries, composes frozen speech experts to surpass the 130B monolith \texttt{Chimera-130B}, and couples frozen \texttt{Wan2.1} video diffusion with a 100\% frozen \texttt{pi0.5} policy (15.0\% lower \texttt{LIBERO} error), showing that foundation models need not swallow every modality when differentiable latent bridging can grow specialist organs around drift-free anchors.}

\begin{document}
\maketitle
\thispagestyle{empty}
\clearpage
{\CompactContents\tableofcontents}
\clearpage

\afterpage{%
\begin{figure}[H]
  \centering
  \includegraphics[width=\textwidth]{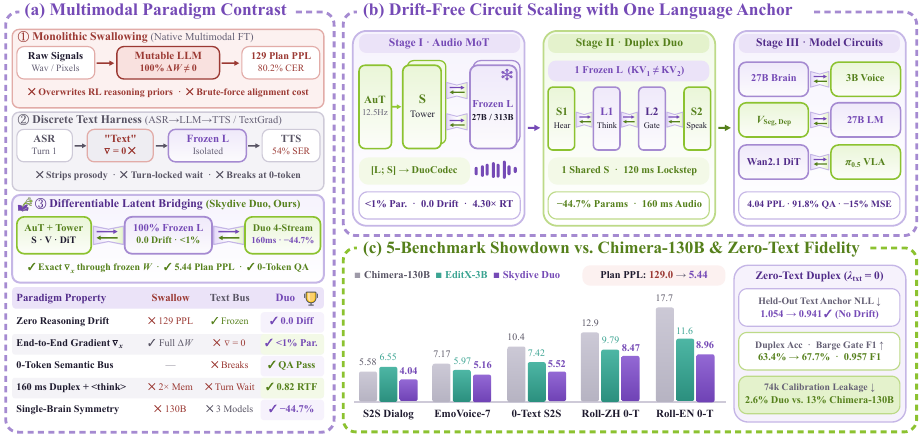}
  \caption{\textbf{Paradigm contrast, drift-free circuit scaling, and multi-benchmark comparison.} \textbf{(a)} Contrasting monolithic swallowing ($\Delta W \neq 0$, severe planning drift), discrete text harnesses ($\nabla = 0$, prosody loss, turn-locking, and 0-token failure), and our differentiable latent bridging (exact $\nabla_x$ across frozen backbones with zero drift). \textbf{(b)} Drift-free three-stage scaling ladder unfolding one frozen language anchor from unified Audio MoT (\emph{Stage I}) to dual-history full-duplex \texttt{Duo} (\emph{Stage II}) and growable cross-modal circuits (\emph{Stage III}). \textbf{(c)} Perplexity comparison across five multi-turn S2S and zero-text continuation benchmarks against \texttt{EditX-3B} and \texttt{Chimera-130B} (\emph{left}), alongside held-out language anchor preservation under zero-text duplex adaptation ($\lambda_{\text{txt}} = 0$, \emph{right}).}\label{fig:intro_paradigm}
\end{figure}
}
\section{Introduction}

Bridging modalities matters. To act in the physical and conversational world, a post-trained large language model (LLM) must exchange high-frequency continuous signals with sensory streams while keeping its reinforcement-learning (RL) reasoning intact~\cite{guo2025deepseek,comanici2025gemini,yu2026longr,ping2026longact} (Figure~\ref{fig:teaser}). Yet prevailing multimodal architectures force a false choice between swallowing everything and relaying discrete text (Figure~\ref{fig:intro_paradigm}a). Native multimodal training forces a single LLM to swallow heterogeneous signals by tokenizing raw inputs and applying brute-force cross-modal alignment directly to backbone weights, overwriting fragile reasoning priors while spending massive capacity on low-level signal reconstruction~\cite{team2024chameleon,zhang2023speechgpt,huang2025step,xu2025qwen25omni}. Modular cascades and prompt-level agent harnesses, such as piping automatic speech recognition (ASR) into a frozen LLM and then into text-to-speech (TTS) synthesis, protect backbone weights but squeeze rich temporal streams through a discrete text bottleneck, discarding vocal prosody and millisecond timing, severing end-to-end gradients, and enforcing turn-by-turn waiting~\cite{huang2024audiogpt,khattab2023dspy,yuksekgonul2024textgrad}. Nowhere is this dilemma sharper than in full-duplex speech dialogue, where swallowing raw waveforms without a perceptual prior collapses comprehension, relying on surface transcripts fails under quiet or overlapping speech and homophone slips, and duplicating separate listening and speaking backbones doubles memory and adaptation cost~\cite{defossez2024moshi,ma2025language,wang2024freeze}.

Two structural properties of pretrained transformers reveal why neither compromise is necessary. Even when an LLM's pretrained weights remain frozen, every linear projection still propagates exact input-activation gradients backward from downstream losses to external ports, making continuous cross-model coupling end-to-end differentiable without touching the backbone. At the same time, concurrent listening, silent reasoning, and speaking in full-duplex dialogue draw on the exact same linguistic-acoustic prior and differ only in their evolving causal histories (\texttt{Duo}). Rather than mutating an LLM to swallow raw streams or trapping it behind a non-differentiable text wrapper, we can wire specialized temporal streams onto one frozen LLM through \textbf{differentiable latent bridging} (Figure~\ref{fig:teaser}, center, and Figure~\ref{fig:intro_paradigm}a).

To bridge this gap, we introduce \textbf{Skydive Duo} (Figure~\ref{fig:intro_paradigm}b). For drift-free unified multimodality (\emph{Stage~I}), Skydive Duo couples a frozen LLM with a lightweight speech tower and a causal incremental audio encoder (\texttt{AuT}) via layer-wise grouped low-rank additive projections (\texttt{CrossLink}), predicting discrete vector-quantized (VQ) speech tokens (\texttt{DuoCodec}) from concatenated hidden states without quadratic cross-attention overhead. To move from half-duplex monologue to full-duplex speech without multiplying weights (\emph{Stage~II}), we unfold this bridged unit into four state-isolated streams (\texttt{S1}, \texttt{L1}, \texttt{L2}, and \texttt{S2}) that share the same frozen LLM and speech tower while communicating across a symmetric \texttt{L1}-to-\texttt{L2} latent bridge (Figure~\ref{fig:teaser}, left). Training runs in millisecond lockstep over large-scale natural two-track conversations with a non-destructive vocalization gate (\texttt{outspoken}) that mutes audio output during listening, \texttt{<think>}, and \texttt{<tool\_call>} spans while keeping language hidden states and key-value (KV) caches intact.

Each level of this design directly resolves a failure mode of prior paradigms. Keeping language weights frozen across 27B and 313B Mixture-of-Experts (MoE) backbones updates under 1\% of total parameters with zero text-path drift, yet reaches \texttt{4.30x} real-time unified speech recognition and controllable synthesis where raw-waveform swallowing without a perceptual bridge collapses. Unfolding that single frozen backbone and shared speech tower across dual histories cuts trainable duplex parameters by 44.7\% relative to untied streams and delivers \texttt{160 ms} first-audible responses in live real-time conversation, while improving held-out language perplexity even under zero text supervision (Figure~\ref{fig:intro_paradigm}c, right). Most tellingly, when listening-stream text decoding is shut off completely so that any discrete text cascade fails outright, our continuous \texttt{L1}-to-\texttt{L2} latent bridge still answers unseen spoken queries, and bridges frozen 27B reasoning and 3B speech specialists~\cite{yan2025step} to surpass the 130B monolith \texttt{Chimera-130B}~\cite{huang2025step} on multi-turn dialogue and zero-text continuation at under one-quarter active scale (Figure~\ref{fig:teaser}, right, and Figure~\ref{fig:intro_paradigm}c, left). Extending this latent bridging mechanism beyond speech (\emph{Stage~III}, Figure~\ref{fig:intro_paradigm}b) catalyzes multi-track visual streams without visual LoRA and couples a frozen \texttt{Wan2.1}~\cite{wan2025wan} video diffusion model with a 100\% frozen \texttt{pi0.5}~\cite{intelligence2025pi_} action policy to reduce \texttt{LIBERO}~\cite{liu2023libero} trajectory error by 15.0\%. Keeping validated backbones frozen as drift-free anchors while attaching new trainable specialists whenever capacity saturates turns static foundation models into growable organisms, charting a modular path toward recursive self-improvement (RSI)~\cite{zelikman2023self,zhang2026darwin,huang2026levels} via anchored \emph{next-organ prediction}.

\Needspace{6\baselineskip}
In summary, our main contributions are threefold:
\begin{itemize}
    \item \textbf{Bridge, not swallow.} We propose \textbf{Skydive Duo}, a drift-free Mixture-of-Transformers (MoT)~\cite{liang2024mixture} framework that bridges frozen 27B and 313B-MoE LLMs with specialized speech towers rather than swallowing raw tokens into mutable backbone weights, and uncover the asymmetric boundary laws governing causal perception and phase-invariant generation.
    \item \textbf{One brain, dual histories.} We introduce a symmetric weight-shared four-stream full-duplex circuit (\texttt{Duo}) that reuses one frozen LLM and one shared speech tower across isolated listening-thinking and speaking histories with lockstep two-track training and non-destructive silence gating, nearly halving trainable parameters while enabling real-time duplex speech.
    \item \textbf{Differentiable latent bridging.} We formulate and validate layer-wise continuous coupling across frozen specialists beyond discrete text harnesses, demonstrating zero-text semantic routing, compact speech bridging beyond monolithic scale, and plug-and-play organ growth across audio-visual world streams and diffusion-policy circuits toward a differentiable latent harness for anchored RSI.
\end{itemize}

\section{Related Work}
\label{sec:related_work}

\subsection{Native Multimodal Alignment and Mixture-of-Transformers}

Prevailing multimodal models acquire new senses by forcing the language trunk to swallow heterogeneous tokens via direct weight updates. Early-fusion and speech-language monoliths, including Chameleon~\cite{team2024chameleon}, SpeechGPT~\cite{zhang2023speechgpt}, SpiRit-LM~\cite{nguyen2024spirit}, GPT-4o~\cite{hurst2024gpt}, GLM-4-Voice~\cite{zeng2024glm}, Step-Audio~\cite{huang2025step}, and Qwen2.5-Omni~\cite{xu2025qwen25omni}, absorb discretized sensory tokens into a mutable trunk, while grounded perception and world-action models such as Flamingo~\cite{alayrac2022flamingo}, LLaVA~\cite{liu2023visual}, Cambrian-1~\cite{tong2024cambrian}, GroundingPI~\cite{yu2026groundingpi}, and UniWAM~\cite{song2026uniwam} align encoders and action heads via trunk updates or LoRA~\cite{hu2021lora}, expending heavy alignment compute while risking post-trained RL reasoning drift.

To reduce cross-modal interference, CogVLM~\cite{wang2024cogvlm} adds visual expert matrices, Transfusion~\cite{zhou2025transfusion}, MoT~\cite{liang2024mixture}, and BAGEL~\cite{deng2025emerging} untie modality projections under shared global self-attention, and LMFusion~\cite{shi2026lmfusion} pairs a frozen LLM with an image diffusion branch. Yet prior MoT designs train from scratch or incur quadratic cross-modal attention without characterizing asymmetric speech interfaces. Following our \emph{bridge, not swallow} principle (\emph{Stage~I}), Skydive Duo advances MoT to drift-free frozen post-trained LLMs, replacing quadratic cross-attention with linear-cost additive low-rank \texttt{CrossLink} bridges while establishing asymmetric causal perception and phase-invariant generation boundaries.

\subsection{Full-Duplex Speech Dialogue Systems}

Live spoken conversation requires concurrent listening, reasoning, turn-taking, and vocalizing. Dual-channel dGSLM~\cite{nguyen2023generative} models two-speaker acoustics without text, Moshi~\cite{defossez2024moshi} pairs parallel audio streams with a time-aligned inner monologue, and LSLM~\cite{ma2025language}, SyncLLM~\cite{veluri2024beyond}, and Mini-Omni2~\cite{xie2024mini} introduce streaming fusion, periodic clocking, or command barge-in, while Full-Duplex-Bench-v3~\cite{lin2026full} exposes tool-use fragility under spoken disfluencies and Freeze-Omni~\cite{wang2024freeze} wraps a frozen LLM with chunked speech adapters. However, fine-tuned duplex monoliths risk eroding reasoning and tool competence, whereas existing frozen-LM pipelines split listening encoders from speaking decoders without layer-wise latent bridges or symmetric stream sharing. Skydive Duo resolves both limits through a \emph{one-brain, dual-history} formulation (\emph{Stage~II}): \texttt{Duo} unfolds one frozen LLM and one shared speech tower across four state-isolated lockstep streams with non-destructive silence gating, nearly halving trainable duplex parameters while enabling open listening, silent \texttt{<think>} and \texttt{<tool\_call>} reasoning, zero-transcript-wait responses, and instant barge-in pivoting.

\subsection{From Discrete Harnesses to Differentiable Latent Circuits}

Coordinating frozen specialists without mutating weights raises the systems question of how modules should communicate. Tool cascades including HuggingGPT~\cite{shen2023hugginggpt} and AudioGPT~\cite{huang2024audiogpt}, prompt optimizers such as DSPy~\cite{khattab2023dspy} and TextGrad~\cite{yuksekgonul2024textgrad}, visual-to-code RL agents such as CodingDINO~\cite{yu2026codingdino}, and memory harnesses such as MemSteer~\cite{huang2026memsteer} communicate via discrete text or symbolic code, protecting frozen weights at the cost of stripping vocal prosody and spatial dynamics, severing activation gradients, and failing whenever intermediate text is muted.

On the continuous side, CALM~\cite{bansal2024llm} composes LLMs via cross-attention, and modular world-action ecosystems including Wan2.1~\cite{wan2025wan}, OpenWAM~\cite{wang2026openwam}, and LD4WAM~\cite{shen2026ld4wam} complement speech and control specialists such as Step-Audio-EditX~\cite{yan2025step}, pi0.5~\cite{intelligence2025pi_}, AffordanceVLA~\cite{yu2026affordancevla}, and VLM joint denoisers~\cite{gong2026vision}, yet still rely on quadratic cross-attention adapters or policy fine-tuning. Skydive Duo unifies drift-free preservation with end-to-end differentiability through \emph{differentiable latent bridging} (\emph{Stage~III}), routing continuous semantics and exact input-activation gradients across frozen speech, spatial vision, and diffusion-policy organs even under zero intermediate text emission.

\subsection{Multimodal Integration and Organ Growth for Frontier Backbones}

This non-destructive bridging paradigm speaks directly to the scaling trajectory of frontier foundation models. Across RL-trained reasoning trunks including DeepSeek-R1~\cite{guo2025deepseek}, LongR~\cite{yu2026longr}, and LongAct~\cite{ping2026longact}, alongside multimodal frontier lineages represented by GPT-4o~\cite{hurst2024gpt} and Gemini 2.5~\cite{comanici2025gemini} (and continuing in recent flagship systems such as GPT-6.3 Astra, Claude Fable 5.2, and Gemini 4), heavy language backbones concentrate immense post-training investment while facing growing demands for live sensory-motor interaction. Meanwhile, RSI frameworks including STOP~\cite{zelikman2023self} and the Darwin G\"odel Machine~\cite{zhang2026darwin}, together with self-evolving embodied roadmaps~\cite{huang2026levels}, evolve discrete code or agent scaffolding around fixed neural capacity rather than growing new continuous pathways. We hypothesize that freezing heavy frontier backbones as conserved, drift-free anchors while attaching and bridging new trainable specialist organs on demand turns static foundation models into growable organisms, offering a lossless blueprint for frontier multimodality and architectural RSI via anchored \emph{next-organ prediction}.

\section{Method}
\label{sec:method}

\textbf{Skydive Duo} is a \textbf{differentiable latent bridging} framework for drift-free multimodality that resolves the dilemma between monolithic token swallowing and discrete text relaying by wiring continuous sensory-motor organs onto frozen LLMs (\emph{Frozen-LM}) without mutating pretrained backbone weights. Following our three-stage scaling design, we first detail our Frozen-LM Audio MoT architecture, asymmetric speech boundary interfaces, and grouped low-rank \texttt{CrossLink} operator (\emph{Stage~I}, Section~\ref{sec:method_mot}, Figure~\ref{fig:method_mot}). We next unfold one frozen LLM and one shared speech tower across dual causal histories to form \texttt{Duo}, a symmetric four-stream full-duplex circuit trained in millisecond lockstep (\emph{Stage~II}, Section~\ref{sec:method_duplex}, Figure~\ref{fig:method_duplex}), and finally generalize continuous latent bridging across heterogeneous frozen speech, vision, and diffusion-policy specialists (\emph{Stage~III}, Section~\ref{sec:method_harness}).

\subsection{Frozen-LM Audio MoT and Differentiable Low-Rank CrossLink}
\label{sec:method_mot}

\begin{figure}[t!]
  \centering
  \includegraphics[width=\textwidth]{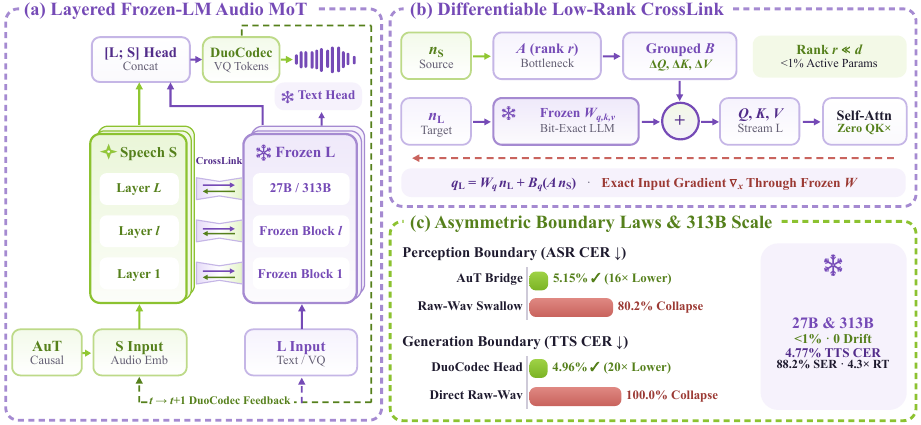}
  \caption{\textbf{Layered Frozen-LM Audio MoT and asymmetric boundary laws.} \textbf{(a)} Causal \texttt{AuT} and lightweight speech tower $S$ couple layer-by-layer with a frozen LLM $L$ to predict autoregressive \texttt{DuoCodec} tokens while leaving $L$'s text head intact. \textbf{(b)} Grouped low-rank \texttt{CrossLink} residuals avoid quadratic cross-attention (\texttt{Zero QK$\times$}) while backpropagating exact input gradients $\nabla_x$ through frozen weights. \textbf{(c)} Controlled interface ablations show that bypassing causal \texttt{AuT} perception or phase-invariant \texttt{DuoCodec} heads collapses speech recognition and synthesis.}\label{fig:method_mot}
\end{figure}

\paragraph{Frozen-LM Anchor and Asymmetric Phase Boundaries.}
Post-trained RL reasoning depends on delicate layer-wise activation trajectories~\cite{ping2026longact} that direct multimodal weight updates easily perturb. In our \emph{Frozen-LM} formulation, all pretrained LLM backbone parameters $\Theta_L^{\star}$ remain frozen (stored in native floating-point or post-training quantized format~\cite{frantar2022gptq}) as a drift-free reasoning anchor, while multimodal adaptation is delegated to external specialist towers, layer-wise bridges, and optional modality-gated low-rank residuals that activate only on multimodal inputs and vanish identically on pure text ($\mu = 0$, Appendix~\ref{app:arch_codec}). This preserves exact text-path behavior by default while remaining flexible when downstream multimodal tasks benefit from lightweight gated adaptation, yet bridging rather than swallowing continuous speech still requires input and output interfaces that respect its phase asymmetry (Figure~\ref{fig:method_mot}a,c). On the perception side, raw waveforms exhibit rapid phase fluctuations that overwhelm general transformer layers when ingested directly. We therefore encode incoming audio incrementally through a causal streaming audio encoder (\texttt{AuT}) that feeds phase-robust, step-aligned embeddings into a lightweight trainable speech tower $S$ ($D$ layers, width $d_S$) running parallel to the frozen LLM $L$ ($D$ layers, width $d_L$). On the generation side, directly regressing waveforms or complex spectra from autoregressive states collapses under phase sensitivity. To form a phase-invariant target that preserves vocal timbre and prosody, we concatenate normalized top states $[h_L^{(D)} \,\|\, h_S^{(D)}]$ to predict discrete speech tokens from \texttt{DuoCodec}~\cite{zeghidour2021soundstream,defossez2022high,du2024cosyvoice}, factorizing each \texttt{24 ms} frame (or \texttt{80 ms} grouped step) into interleaved coarse semantic and fine acoustic codebooks. Committed \texttt{DuoCodec} tokens drive a streaming vocoder and feed back autoregressively from step $t$ to $t+1$ into both $S$ and $L$, leaving $L$'s native text head untouched (Figure~\ref{fig:method_mot}a).

\paragraph{Grouped Low-Rank Additive CrossLink.}
Standard cross-attention or sequence concatenation across parallel towers incurs $\mathcal{O}(T^2 d)$ quadratic overhead on long streams. To exchange continuous states across every block at linear $\mathcal{O}(T d r)$ projection cost with zero cross-tower attention matrix multiplication (\texttt{Zero QK$\times$}, Figure~\ref{fig:method_mot}b), \texttt{CrossLink} injects grouped low-rank residuals directly into the target tower's linear projections. Given pre-normalized states $n_L \in \mathbb{R}^{d_L}$ and $n_S \in \mathbb{R}^{d_S}$ at layer $l$ and aligned step $t$, a shared down-projection $A \in \mathbb{R}^{r \times d_S}$ compresses $n_S$ into a rank-$r$ latent bottleneck ($r \ll \min(d_L, d_S)$), and grouped up-projections $B_q, B_k, B_v$ add query, key, and value increments prior to $L$'s self-attention:
\begin{equation}
\begin{gathered}
q_L = W_q n_L + B_q (A n_S), \qquad k_L = W_k n_L + B_k (A n_S), \qquad v_L = W_v n_L + B_v (A n_S),
\end{gathered}
\label{eq:crosslink}
\end{equation}
where $W_q, W_k, W_v$ are frozen projection weights of $L$. Analogous grouped bridges couple the feed-forward (and gated recurrent) ports and the reverse $L \to S$ direction, with $B_{\cdot}$ zero-initialized so every bridged block starts as an exact identity of the pretrained backbone~\cite{hu2021lora,zhang2023adding}.

\paragraph{Exact Input-Activation Gradients and Zero-Drift Fallback.}
Freezing $\Theta_L^{\star}$ turns the LLM into a lossless gradient conduit rather than a non-differentiable black box. Under any downstream acoustic or semantic loss $\mathcal{L}$, each frozen projection skips weight-gradient accumulation while returning exact Jacobian-transpose gradients with respect to its input activation $n_L$ and bottleneck $z_S = A n_S$ (Figure~\ref{fig:method_mot}b):
\begin{equation}
\nabla_{n_L} \mathcal{L} = \sum_{p \in \{q,k,v\}} W_p^\top \nabla_{p_L} \mathcal{L}, \qquad \nabla_{z_S} \mathcal{L} = \sum_{p \in \{q,k,v\}} B_p^\top \nabla_{p_L} \mathcal{L}.
\label{eq:exact_grad}
\end{equation}
Propagating $\nabla_{n_L} \mathcal{L}$ recursively across all $D$ frozen blocks routes end-to-end supervision into every upstream \texttt{CrossLink} matrix and tower $S$ without updating $\Theta_L^{\star}$. Gating off multimodal routing ($\mu = 0$) on pure text inputs makes all bridge residuals vanish identically, guaranteeing zero text-path drift.

\subsection{Symmetric Dual-History Full-Duplex Circuit (Duo)}
\label{sec:method_duplex}

\begin{figure}[t!]
  \centering
  \includegraphics[width=\textwidth]{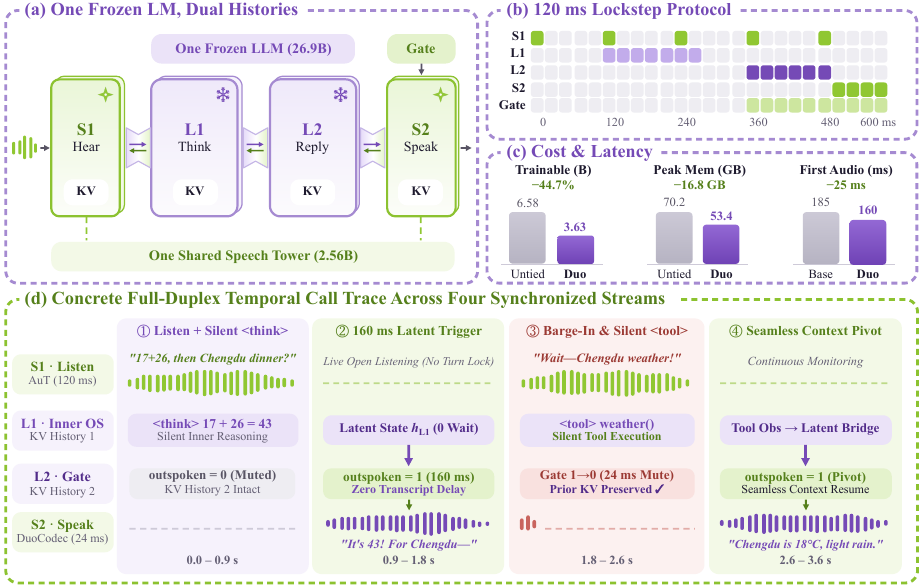}
  \caption{\textbf{Symmetric four-stream full-duplex circuit (\texttt{Duo}) and real-time temporal trace.} \textbf{(a)} \texttt{Duo} unfolds one frozen LLM ($L_1, L_2$) and one shared speech tower ($S_1, S_2$) across four isolated causal KV histories coupled by symmetric \texttt{CrossLink} bridges. \textbf{(b)} Streams advance in \texttt{120 ms} lockstep ticks (five \texttt{24 ms} slots) under non-destructive vocalization gating. \textbf{(c)} Two-fold weight symmetry nearly halves trainable parameters while lowering peak memory and first-audible latency. \textbf{(d)} Four-stage call trace of silent \texttt{<think>}, zero-wait speech via $h_{L_1}$, \texttt{24 ms} barge-in muting with silent tool calls, and context pivoting.}\label{fig:method_duplex}
\end{figure}

\paragraph{Two-Fold Weight Symmetry over Isolated Causal Histories.}
To scale from half-duplex monologue to live conversation without duplicating backbones, we exploit the \emph{one-brain, dual-history} property that concurrent listening, silent reasoning, and speaking share one linguistic-acoustic prior and differ only in their causal histories. As shown in Figure~\ref{fig:method_duplex}a, \texttt{Duo} unfolds one bridged $(L, S)$ unit into four concurrent streams $(S_1, L_1, L_2, S_2)$: $S_1$ encodes live user audio, $L_1$ maintains listening and silent inner-reasoning context, $L_2$ governs response planning and vocalization gating, and $S_2$ synthesizes streaming \texttt{DuoCodec} tokens. Across all layers, \texttt{Duo} enforces strict two-fold weight sharing while isolating each stream's causal cache $\mathcal{H}_{m,t}$ (attention KV caches and causal states):
\begin{equation}
\begin{gathered}
\Theta_{L_1} \equiv \Theta_{L_2} \equiv \Theta_L^{\star}, \qquad \Theta_{S_1} \equiv \Theta_{S_2} \equiv \Theta_S, \qquad \mathcal{H}_{L_1,t} \neq \mathcal{H}_{L_2,t}, \qquad \mathcal{H}_{S_1,t} \neq \mathcal{H}_{S_2,t}.
\end{gathered}
\label{eq:duo_symmetry}
\end{equation}
Intra-side modality bridges $(S_1 \leftrightarrow L_1)$ and $(S_2 \leftrightarrow L_2)$ share \texttt{CrossLink} weights, while a symmetric low-rank latent bridge $(L_1 \leftrightarrow L_2)$ couples hidden states across residual mixer and feed-forward ports.

\paragraph{Millisecond Lockstep Clocking and Non-Destructive Silence Gating.}
All four streams advance on a unified real-time clock of $\Delta \tau = \texttt{24 ms}$ \texttt{DuoCodec} slots, where every $M = 5$ slots form one $\Delta T = \texttt{120 ms}$ lockstep tick (Figure~\ref{fig:method_duplex}b). Within each tick, $S_1$ processes the incoming \texttt{120 ms} audio window via causal \texttt{AuT} into $L_1$, which can silently emit internal \texttt{<think>} tokens for multi-step reasoning and execute \texttt{<tool\_call>} queries while user speech is still underway (Figure~\ref{fig:method_duplex}d). Bypassing the turn-locked transcript wait of discrete text cascades, the $L_1 \leftrightarrow L_2$ bridge routes continuous hidden states $h_{L_1,t}$ directly into $L_2$ to predict a per-slot vocalization gate $g_t = \sigma(w_g^\top h_{L_2,t}) \in [0, 1]$ (\texttt{outspoken}). Closing $g_t = 0$ during listening, silent \texttt{<think>} or \texttt{<tool\_call>} spans, or user barge-in mutes $S_2$ within one \texttt{24 ms} slot without clearing or truncating $\mathcal{H}_{L_1,t}$ or $\mathcal{H}_{L_2,t}$, allowing $L_2$ and $S_2$ to pivot seamlessly once $g_t$ reopens.

\paragraph{Channel-Symmetric Two-Track Training Objective.}
We train \texttt{Duo} end-to-end on natural two-channel dialogues without hand-crafted turn-taking state machines, randomly swapping the two speaker channels with $50\%$ probability to match the parameter symmetry of Equation~\ref{eq:duo_symmetry}. With ground-truth vocalization indicator $y_{g,t} \in \{0, 1\}$ and target \texttt{DuoCodec} tokens $c_t$, the lockstep objective combines active-span codec negative log-likelihood, gate binary cross-entropy, and optional text and inner-reasoning supervision weighted by $\lambda_{\text{txt}} \ge 0$:
\begin{equation}
\mathcal{L}_{\text{Duo}} = \sum_{t} \Big( y_{g,t}\,\mathcal{L}_{\text{codec}}(c_t \mid h_{L_2,t}, h_{S_2,t}) + \lambda_g\,\mathcal{L}_{\text{BCE}}(g_t, y_{g,t}) + \lambda_{\text{txt}}\,\mathcal{L}_{\text{txt}}(t) \Big).
\label{eq:duo_loss}
\end{equation}
Because $\Theta_L^{\star}$ remains frozen, setting $\lambda_{\text{txt}} = 0$ supports pure speech-to-speech duplex adaptation on raw two-track audio without eroding the language anchor.

\subsection{Differentiable Latent Bridging Across Frozen Specialists}
\label{sec:method_harness}

\paragraph{Composing Synchronous and Multi-Track Frozen Organs.}
Equation~\ref{eq:exact_grad} generalizes naturally from a single speech-language pair to a modular circuit of $K$ frozen (or state-isolated) specialists $\{\mathcal{F}_k(\Theta_k^{\star})\}_{k=1}^K$, where growing a new sensory or generative organ around drift-free anchors reduces to learning lightweight hidden-layer bridges $\mathcal{B}_{j \to k}$. For step-synchronized autoregressive specialists, $\mathcal{B}_{j \to k}$ takes the layer-wise \texttt{CrossLink} form of Equation~\ref{eq:crosslink}. This directly supports bridging our frozen reasoning backbone $L_2$ onto an external frozen speech synthesis specialist (Step-Audio-EditX~\cite{yan2025step}) for expressive voice generation, as well as sharing one vision tower $V$ across state-isolated segmentation and depth streams ($V_{\text{Seg}} \leftrightarrow L \leftrightarrow V_{\text{Depth}}$ with $\text{LoRA}_{\text{vis}} = 0$, Figure~\ref{fig:disc_crossmodal}a) so the frozen LLM hub catalyzes cross-track semantic alignment without paired supervision on every track.

\paragraph{Latent Buffer Ports for Diffusion-Policy Circuits.}
When coupling specialists that evolve over distinct iterative denoising schedules rather than token-locked ticks, we instantiate $\mathcal{B}_{j \to k}$ as a compact trainable latent buffer (\texttt{Buffer S/P}, Figure~\ref{fig:disc_crossmodal}b) with low-rank read projections and zero-initialized write-back ports. In bridging a frozen video diffusion transformer (\texttt{Wan2.1}~\cite{wan2025wan}) with a 100\% frozen flow-matching~\cite{lipman2022flow,shen2026ld4wam,gong2026vision} action policy (\texttt{pi0.5}~\cite{intelligence2025pi_}), the buffer reads intermediate spatial-temporal DiT states and injects condensed future-world conditioning directly into the policy's Euler denoising blocks, guiding continuous control without decoding intermediate video pixels or discrete text.

\section{Experiments}
\label{sec:experiments}
\ifdefined\BenchmarkTableFont\else
\newcommand{\BenchmarkTableFont}{\normalfont}
\newcommand{\BenchHead}[1]{\begin{tabular}{@{}c@{}}#1\end{tabular}}
\colorlet{benchmarktype}{black!8}
\definecolor{benchmarkpurple}{HTML}{F5F1FA}
\definecolor{benchmarkgreen}{HTML}{F0F3E8}
\fi

We validate Skydive Duo through experiments that answer four questions.

\begin{duoquestions}
\textcolor{blue!70!black}{\textbf{\textit{Q1:}}} Can bridging specialized boundary interfaces onto a frozen LLM unlock unified speech understanding and generation without swallowing raw signals into backbone weights?

\textcolor{blue!70!black}{\textbf{\textit{Q2:}}} Can duplicating causal stream histories (\texttt{Duo}) instead of model weights turn a unified frozen-LM speech model into a low-cost, real-time full-duplex system with silent internal reasoning?

\textcolor{blue!70!black}{\textbf{\textit{Q3:}}} Does differentiable latent bridging transmit continuous semantics and gradients where discrete text harnesses fail, and how effectively can it bridge heterogeneous frozen experts?

\textcolor{blue!70!black}{\textbf{\textit{Q4:}}} Does the same latent bridging mechanism allow frozen models to grow new sensory and action organs beyond speech, from visual world streams to diffusion-policy circuits?
\end{duoquestions}

\subsection{Unified Speech Understanding and Generation}
\label{sec:exp_mot}

\paragraph{Evaluation Setup.}
We couple our causal streaming audio encoder (\texttt{AuT}), lightweight speech tower $S$, and autoregressive \texttt{DuoCodec} head onto two frozen post-trained language trunks: the dense-hybrid language trunk of \texttt{Qwen3.8-27B} ($26.9$B language parameters, denoted \textbf{27B}) and the sparse MoE language trunk of \texttt{GLM-5.3-Flash}~\cite{zeng2026glm} ($313.2$B total and $16.0$B active language parameters, denoted \textbf{313B-MoE}), updating under 1\% of backbone-equivalent bridge parameters. On the primary 27B anchor, we evaluate both the 41.7\,Hz interleaved \texttt{DuoCodec} configuration (\texttt{Skydive Duo-27B}) and a 12.5\,Hz grouped-frame configuration (\texttt{Skydive Duo-27B-Fast}) alongside quantized frozen-backbone inference~\cite{frantar2022gptq}, while adapting the 313B-MoE anchor for 4,800 steps to test sparse-MoE scaling. Text-backbone preservation is verified via maximum logit deviation ($\Delta_{\max} \downarrow$) on neutral text probes with speech-to-language routing gated off. Speech understanding spans 17-subset multilingual ASR across AISHELL-1~\cite{bu2017aishell}, FLEURS~\cite{conneau2023fleurs}, Common Voice~\cite{ardila2020common}, LibriSpeech, MLS, and KeSpeech (Mandarin CER $\downarrow$ and English WER $\downarrow$), bilingual emotion recognition on ESD~\cite{zhou2021seen} (accuracy $\uparrow$), and spoken tool use under disfluency on Full-Duplex-Bench-v3~\cite{lin2026full}. Speech generation covers controllable TTS scored via round-trip Whisper~\cite{radford2023robust} strict CER $\downarrow$ and CAM++~\cite{wang2023cam++} speaker similarity (SIM $\uparrow$), zero-reference pitch-directed synthesis ($F_0$ direction accuracy $\uparrow$), and steady-state decoding speed ($\times\text{RT} \uparrow$). Protocol definitions and per-subset results appear in Appendices~\ref{app:train_eval} and~\ref{app:exp_mot}.

\paragraph{Drift-Free Speech Understanding and Synthesis.}
Table~\ref{tab:exp_mot_main} shows that freezing pretrained LLM weights guarantees exact text-path preservation ($\Delta_{\max} = 0.0$) across both dense-hybrid and sparse-MoE backbones while unlocking bidirectional speech competence. Without updating pretrained language or MoE-router weights, \texttt{Skydive Duo-27B} pairs accurate multilingual recognition (5.15\% Mandarin CER and 3.85\% English WER) with speaker-consistent controllable synthesis and exact zero-reference pitch control, while scaling to the frozen 313B-MoE anchor sharpens synthesis further to 4.77\% strict CER. Grouping codec frames in \texttt{Skydive Duo-27B-Fast} accelerates steady-state decoding to \texttt{4.30x} real time and lifts paralinguistic emotion accuracy to 88.20\% on ESD, while spoken tool-use competence on Full-Duplex-Bench-v3 remains intact because the frozen reasoning trunk suffers zero alignment drift.

\begin{table}[htbp]
  \centering
  \BenchmarkTableFont
  \caption{\textbf{Unified speech understanding, controllable synthesis, and backbone preservation across frozen LLMs.} Bridging specialized speech towers onto frozen backbones unlocks accurate recognition, controllable synthesis, and high-throughput decoding with exact zero text-path drift ($\Delta_{\max} \downarrow$), whereas direct waveform ingestion collapses comprehension.}
  \label{tab:exp_mot_main}
  \begingroup
  \fontsize{8}{9.7}\selectfont
  \setlength{\tabcolsep}{3.5pt}
  \renewcommand{\arraystretch}{1.15}
  \resizebox{\linewidth}{!}{%
  \begin{NiceTabular}{@{}>{\raggedright\arraybackslash}p{142pt}cccccccc@{}}
  \CodeBefore
    \rowcolor{benchmarktype}{3}
    \rowcolor{benchmarktype}{5}
    \rowcolor{benchmarkpurple}{6,7,8}
  \Body
  \toprule
  & & \multicolumn{2}{c}{\textbf{Multilingual ASR}} & \textbf{Emotion} & \multicolumn{2}{c}{\textbf{Controllable TTS}} & \textbf{Zero-Ref $F_0$} & \textbf{Speed} \\
  \cmidrule(lr){3-4}\cmidrule(lr){5-5}\cmidrule(lr){6-7}\cmidrule(lr){8-8}\cmidrule(lr){9-9}
  \textbf{Model Variant} & \BenchHead{Drift\\$\Delta_{\max}\downarrow$} & \BenchHead{ZH CER\\$\downarrow$} & \BenchHead{EN WER\\$\downarrow$} & \BenchHead{ESD Acc\\$\uparrow$} & \BenchHead{CER\\$\downarrow$} & \BenchHead{SIM\\$\uparrow$} & \BenchHead{CER $\downarrow$ /\\$F_0$ $\uparrow$} & \BenchHead{$\times$RT\\$\uparrow$} \\
  \midrule
  \multicolumn{9}{@{}l}{\hspace{0.4em}\strut\textbf{Direct Waveform Ingestion Baseline (Frozen 27B Backbone, w/o Perceptual Bridge)}} \\
  Raw-Waveform Swallow (64\,ms) & 0.0 & 80.17\% & 82.26\% & 65.80\% & 12.99\% & -- & 0.40\% / -- & -- \\
  \addlinespace[2pt]
  \multicolumn{9}{@{}l}{\hspace{0.4em}\strut\textbf{Differentiable Latent Bridging Across Frozen Backbones (Ours, $<1\%$ Updated Bridge Ratio)}} \\
  Skydive Duo-27B (41.7\,Hz) & 0.0 & \textbf{5.15\%} & \textbf{3.85\%} & 86.80\% & 4.96\% & 0.758 & \textbf{0.00\%} / \textbf{100\%} & 1.14$\times$ \\
  Skydive Duo-27B-Fast (12.5\,Hz) & 0.0 & 5.97\% & 5.72\% & \textbf{88.20\%} & 11.42\% & 0.709 & 2.52\% / \textbf{100\%} & \textbf{4.30$\times$} \\
  Skydive Duo-313B-MoE & 0.0 & 10.84\% & 22.54\% & -- & \textbf{4.77\%} & \textbf{0.759} & \textbf{0.00\%} / 87.5\% & -- \\
  \bottomrule
  \end{NiceTabular}%
  }
  \endgroup
\end{table}

\paragraph{Asymmetric Perceptual and Generative Phase Boundaries.}
Controlled interface ablations (Table~\ref{tab:exp_boundary_ablation} and Figure~\ref{fig:method_mot}c) explain why naive signal swallowing fails on a frozen LLM. On the perceptual boundary, bypassing causal \texttt{AuT} to feed raw waveform blocks directly into tower $S$ floods cross-tower projections with local phase variance, driving recognition error past 80\% and collapsing downstream spoken tool use. A mirror-image failure appears on the generative boundary under matched adaptation budgets: every phase-sensitive output head, whether regressing waveforms directly or applying flow matching over waveforms and complex spectra, fails to converge to intelligible speech and loses speaker identity entirely. Only phase-invariant discrete \texttt{DuoCodec} targets decouple high-frequency phase from semantic-prosodic structure so that low-rank \texttt{CrossLink} residuals align cleanly with frozen language states (extended output-head and residual-codebook sweeps appear in Appendix~\ref{app:exp_boundary}).

\begin{table}[htbp]
  \centering
  \BenchmarkTableFont
  \caption{\textbf{Controlled ablations of perceptual input and generative output boundaries.} Removing causal \texttt{AuT} collapses speech recognition (CER/WER $\downarrow$) and spoken tool use (Pass $\uparrow$), while replacing phase-invariant discrete targets with phase-sensitive waveform or complex-spectrum heads collapses synthesis.}
  \label{tab:exp_boundary_ablation}
  \begingroup
  \fontsize{8}{9.7}\selectfont
  \setlength{\tabcolsep}{3.8pt}
  \renewcommand{\arraystretch}{1.15}
  \resizebox{\linewidth}{!}{%
  \begin{NiceTabular}{@{}>{\raggedright\arraybackslash}p{148pt}cccccc@{}}
  \CodeBefore
    \rowcolor{benchmarktype}{2}
    \rowcolor{benchmarkpurple}{5}
    \rowcolor{benchmarktype}{6}
    \rowcolor{benchmarkpurple}{12}
  \Body
  \toprule
  \textbf{Boundary Configuration} & \BenchHead{Causal\\\texttt{AuT}} & \BenchHead{Phase-Inv.\\Out} & \BenchHead{ASR ZH / EN\\$\downarrow$} & \BenchHead{ESD Acc\\$\uparrow$} & \BenchHead{FDB-v3\\Pass $\uparrow$} & \BenchHead{Stress TTS\\CER $\downarrow$ / SIM $\uparrow$} \\
  \midrule
  \multicolumn{7}{@{}l}{\hspace{0.4em}\strut\textbf{(a) Perceptual Input Boundary (Fixed Interleaved \texttt{DuoCodec} Output Head)}} \\
  Single-Domain Raw Waveform & $\times$ & \checkmark & 264.64\% / 95.94\% & 9.20\% & 2.0\% & 25.82\% / -- \\
  Multi-Domain Raw Waveform & $\times$ & \checkmark & 80.17\% / 82.26\% & 65.80\% & 15.0\% & 24.58\% / -- \\
  Causal \texttt{AuT} Perceptual Bridge & \checkmark & \checkmark & \textbf{5.15\%} / \textbf{3.85\%} & \textbf{86.80\%} & \textbf{56.0\%} & \textbf{14.54\%} / \textbf{0.669} \\
  \addlinespace[2pt]
  \multicolumn{7}{@{}l}{\hspace{0.4em}\strut\textbf{(b) Generative Output Boundary (Matched 800-Step Controlled Adaptation on Stress-Test TTS)}} \\
  Direct Linear Waveform Head & -- & $\times$ & -- & -- & -- & 100.00\% / $-0.083$ \\
  Direct Complex ISTFT Head & -- & $\times$ & -- & -- & -- & 98.58\% / $-0.024$ \\
  Flow-Matching Waveform Head & -- & $\times$ & -- & -- & -- & 101.42\% / $-0.053$ \\
  Flow-Matching Complex STFT Head & -- & $\times$ & -- & -- & -- & 100.00\% / $-0.001$ \\
  Grouped 5-Token Depth Head & -- & \checkmark & -- & -- & -- & 42.18\% / \textbf{0.703} \\
  Interleaved \texttt{DuoCodec} Head & -- & \checkmark & -- & -- & -- & \textbf{29.38\%} / 0.693 \\
  \bottomrule
  \end{NiceTabular}%
  }
  \endgroup
\end{table}

\begin{duonote}
\textbf{\textit{Finding 1:}} Bridging a causal audio encoder and phase-invariant codec heads onto frozen 27B and 313B-MoE LLMs updates under 1\% of parameters with zero text drift to reach \texttt{4.30x} real-time speech recognition and controllable synthesis, whereas swallowing raw waveforms without boundary bridges collapses both comprehension and generation.
\end{duonote}

These results decouple reasoning preservation from sensory interface design: absorbing phase variance at dedicated perceptual and generative boundaries lets lightweight latent bridges endow a frozen LLM with unified speech competence.

\begin{duonote}
\textbf{\textit{Takeaway 1 (Bridge, Don't Swallow):}} Foundation language models need neither brute-force weight mutation nor raw signal ingestion to gain new senses, because bridging specialized boundary interfaces onto a frozen LLM unlocks lossless-backbone multimodal competence at a fraction of monolithic cost.
\end{duonote}

\subsection{Full-Duplex Speech}
\label{sec:exp_duplex}

\paragraph{Two-Fold Weight Symmetry and Sub-Real-Time Serving.}
Scaling turn-based speech models to full-duplex dialogue typically duplicates listening and speaking backbones. As shown in Table~\ref{tab:exp_duplex_efficiency} and Figure~\ref{fig:method_duplex}c, unfolding one frozen LLM ($L_1, L_2$) and one shared speech tower ($S_1, S_2$) across four state-isolated causal histories cuts trainable parameters by 44.7\% (6.58B to 3.63B) and reduces peak memory by 16.8\,GB per device. Combined with onset-aligned 120\,ms lockstep clocking, symmetric \texttt{Duo} lowers mean first-audible latency to \texttt{160 ms}, sharpens multi-speaker overlap detection, and adopts mid-utterance user corrections without false restarts. In live streaming deployment, all four streams execute well within the 120\,ms real-time tick budget (0.822--0.896 RTF) and scale down to 0.395 RTF under tensor parallelism (batched serving and loudness sweeps appear in Appendix~\ref{app:exp_duplex}).

\begin{table}[htbp]
  \centering
  \BenchmarkTableFont
  \caption{\textbf{Full-duplex resource efficiency, real-time serving, and turn-taking control.} Sharing one frozen LLM and one speech tower across four isolated causal histories nearly halves trainable parameters ($\downarrow$), reduces first-audible latency ($\downarrow$), and sustains sub-real-time serving (RTF $\downarrow$).}
  \label{tab:exp_duplex_efficiency}
  \begingroup
  \fontsize{8}{9.7}\selectfont
  \setlength{\tabcolsep}{3.5pt}
  \renewcommand{\arraystretch}{1.15}
  \resizebox{\linewidth}{!}{%
  \begin{NiceTabular}{@{}>{\raggedright\arraybackslash}p{144pt}ccccccc@{}}
  \CodeBefore
    \rowcolor{benchmarkpurple}{5}
  \Body
  \toprule
  & \textbf{Trainable} & \textbf{Peak Mem} & \textbf{First Audio} & \textbf{Barge-In} & \textbf{Overlap} & \multicolumn{2}{c}{\textbf{Tick RTF $\downarrow$ ($<1.0$ = Real-Time)}} \\
  \cmidrule(lr){7-8}
  \textbf{Duplex Architecture} & \BenchHead{Params $\downarrow$} & \BenchHead{/ GPU $\downarrow$} & \BenchHead{Mean / p50 $\downarrow$} & \BenchHead{Pivot $\uparrow$} & \BenchHead{F1 $\uparrow$} & \BenchHead{Live Service} & \BenchHead{Kernel (TP $1 \to 8$)} \\
  \midrule
  Untied 4-Stream Duplex & 6.58B & 70.2\,GB & -- & -- & -- & -- & -- \\
  Base Tied Duplex (Pre-Onset) & \textbf{3.63B} & \textbf{53.4\,GB} & 185 / 170\,ms & 100.0\% & 0.563 & 0.784 & -- \\
  Skydive Duo (Symmetric \texttt{Duo}) & \textbf{3.63B} & \textbf{53.4\,GB} & \textbf{160} / \textbf{135\,ms} & 100.0\% & \textbf{0.632} & \textbf{0.822--0.896} & \textbf{0.896 $\to$ 0.395} \\
  \bottomrule
  \end{NiceTabular}%
  }
  \endgroup
\end{table}

\paragraph{Language Anchor Stability under Zero-Text Duplex Adaptation.}
End-to-end speech-to-speech adaptation on raw conversational audio ordinarily risks eroding text reasoning when transcript supervision is absent. Setting $\lambda_{\text{txt}} = 0$ in Table~\ref{tab:exp_duplex_zerotext} removes all text loss on $L_1$ and $L_2$, optimizing only active-span \texttt{DuoCodec} prediction and the \texttt{outspoken} vocalization gate. Duplex generation, spoken question answering, and barge-in gate F1 all improve steadily, while held-out $L_2$ text-anchor negative log-likelihood drops from 1.054 to 0.941 rather than drifting upward (Figure~\ref{fig:intro_paradigm}c, right), showing that a frozen language anchor guides acoustic bridges into cleaner semantic alignment even without text targets.

\begin{table}[htbp]
  \centering
  \BenchmarkTableFont
  \caption{\textbf{Pure speech-to-speech full-duplex adaptation under zero text supervision ($\lambda_{\text{txt}} = 0$).} Optimizing only codec and vocalization-gate losses improves duplex accuracy ($\uparrow$) and barge-in gating (F1 $\uparrow$) while lowering held-out language anchor NLL ($\downarrow$).}
  \label{tab:exp_duplex_zerotext}
  \begingroup
  \fontsize{8}{9.7}\selectfont
  \setlength{\tabcolsep}{4pt}
  \renewcommand{\arraystretch}{1.15}
  \resizebox{\linewidth}{!}{%
  \begin{NiceTabular}{@{}>{\raggedright\arraybackslash}p{128pt}ccccc@{}}
  \CodeBefore
    \rowcolor{benchmarkpurple}{4}
  \Body
  \toprule
  \textbf{Adaptation Step ($\lambda_{\text{txt}} = 0$)} & \BenchHead{Duplex\\NLL $\downarrow$ / Acc $\uparrow$} & \BenchHead{Barge-In\\NLL $\downarrow$} & \BenchHead{Barge Gate\\F1 $\uparrow$} & \BenchHead{Spoken QA\\NLL $\downarrow$ / Acc $\uparrow$} & \BenchHead{Text Anchor\\NLL $\downarrow$ / Acc $\uparrow$} \\
  \midrule
  Step 0 (Pre-Duplex Init) & 1.789 / 63.4\% & 1.811 & 0.909 & 2.142 / 54.9\% & 1.054 / 72.2\% \\
  Step 100 ($\lambda_{\text{txt}} = 0$) & 1.698 / 66.4\% & 1.788 & 0.949 & \textbf{1.838} / 59.2\% & \textbf{0.917} / \textbf{74.7\%} \\
  Step 200 ($\lambda_{\text{txt}} = 0$) & \textbf{1.658} / \textbf{67.7\%} & \textbf{1.708} & \textbf{0.957} & 1.839 / \textbf{59.5\%} & 0.941 / 73.8\% \\
  \bottomrule
  \end{NiceTabular}%
  }
  \endgroup
\end{table}

\paragraph{Coordinating Open Listening, Silent Reasoning, and Instant Barge-In.}
Figure~\ref{fig:method_duplex}d illustrates how dual histories coordinate real-time conversational behaviors beyond turn-locked cascades. While $S_1$ streams incoming audio continuously, $L_1$ silently performs internal \texttt{<think>} reasoning while $L_2$ keeps \texttt{outspoken} closed with its causal KV cache preserved. Once $h_{L_1}$ signals readiness across the symmetric latent bridge, $L_2$ initiates speech within \texttt{160 ms} without waiting for surface transcription, and upon user barge-in, mutes $S_2$ within one 24\,ms slot while $L_1$ silently dispatches a \texttt{<tool\_call>} to pivot onto the updated request.

\begin{duonote}
\textbf{\textit{Finding 2:}} Sharing one frozen LLM and one speech tower across four state-isolated streams cuts trainable parameters by 44.7\% relative to untied duplex towers, delivering \texttt{160 ms} first-audible responses in real-time conversation while improving language perplexity even under zero text supervision.
\end{duonote}

Concurrent listening, silent reasoning, and vocalization therefore require separate causal histories rather than separate model backbones, turning one frozen-LM speech unit directly into a compact full-duplex circuit.

\begin{duonote}
\textbf{\textit{Takeaway 2 (One Brain, Dual Histories):}} Full-duplex interaction is a dual-history circuit (\texttt{Duo}) rather than a dual-backbone monolith, allowing one frozen LLM and one shared modality tower to listen, think silently, and speak concurrently at nearly half the adaptation footprint.
\end{duonote}

\subsection{Latent Bridges between Frozen Speech Experts}
\label{sec:exp_harness}

\begin{figure}[t!]
  \centering
  \includegraphics[width=\textwidth]{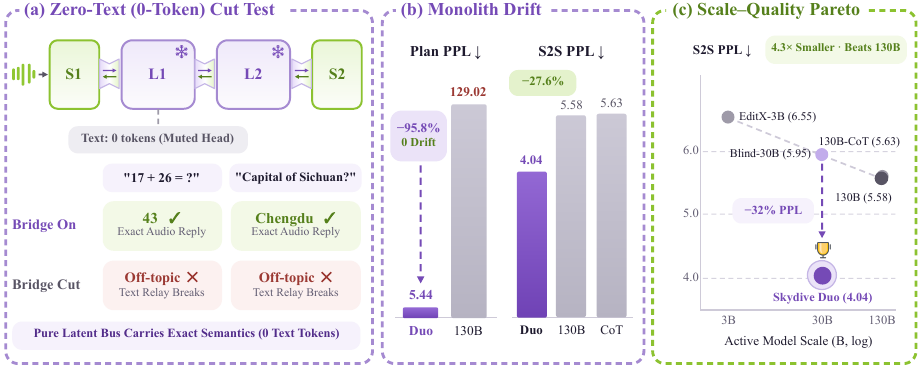}
  \caption{\textbf{Causal validation of differentiable latent bridging and comparison against \texttt{Chimera-130B}.} \textbf{(a)} In the zero-text (\texttt{0-token}) cut test with $L_1$ text decoding muted completely, keeping the $L_1 \leftrightarrow L_2$ bridge active (\emph{Bridge On}) yields exact spoken answers to unseen queries, whereas severing it (\emph{Bridge Cut}) collapses into off-topic templates. \textbf{(b)} On multi-turn S2S dialogue, the 130B native monolith \texttt{Chimera-130B} suffers severe text-planning drift (129.02 PPL $\downarrow$), whereas Skydive Duo preserves frozen 27B planning (5.44 PPL $\downarrow$) to reach 4.04 vs.\ 5.58/5.63 joint S2S PPL $\downarrow$. \textbf{(c)} Scale--quality Pareto frontier surpassing \texttt{Chimera-130B} at under one-quarter active scale.}\label{fig:exp_harness}
\end{figure}

\paragraph{Zero-Text Causal Bridge Intervention.}
To test whether the $L_1 \leftrightarrow L_2$ bridge acts as a self-sufficient semantic bus rather than a residual shortcut alongside surface text, we run a paired causal intervention in fresh sessions by hard-muting $L_1$'s text head so that it emits strictly \texttt{0} text tokens (Figure~\ref{fig:exp_harness}a). Under this \texttt{0-token} regime, every discrete ASR-to-LLM cascade and text-level harness~\cite{khattab2023dspy,yuksekgonul2024textgrad} fails completely. Keeping the $L_1 \leftrightarrow L_2$ latent bridge active (\emph{Bridge On}) produces exact spoken answers to unseen arithmetic and factual audio queries down to whisper-level playback, whereas severing only those cross-stream projections at inference (\emph{Bridge Cut}) collapses responses into off-topic templates.

\paragraph{Overcoming Monolithic Planning Drift at Compact Scale.}
Because continuous latent bridges route semantics across frozen layers without eroding reasoning, we couple our frozen 27B dialogue anchor ($L_2$) with a frozen 3B voice specialist (\texttt{EditX-3B}~\cite{yan2025step}) and evaluate against \texttt{Chimera-130B}, a 130B native speech-language monolith built on Step-Audio~\cite{huang2025step} over the identical 5,120-code \texttt{DuoCodec} vocabulary with unified speech-editing adaptation and without dedicated multi-turn dialogue fine-tuning (Table~\ref{tab:exp_harness_130b}). Measuring the tokenizer-invariant Joint Variational ELBO normalized per target codec token exposes the core weakness of monolithic swallowing (Figure~\ref{fig:exp_harness}b,c): while \texttt{Chimera-130B} renders strong acoustics given oracle transcripts, native multimodal alignment without dedicated dialogue fine-tuning leaves its conversational CoT text planning at 129.02 PPL, stalling end-to-end S2S perplexity at 5.58--5.63. Preserving our frozen 27B planning prior (5.44 PPL) lowers joint multi-turn S2S perplexity to \textbf{4.04} at under one-quarter active scale and outperforms both baselines across all four unconditioned zero-text continuation benchmarks, including unseen emotional speech on \texttt{EmoVoice-7}~\cite{yang2025emovoice}. An exploratory three-specialist bridge wiring a frozen 1.7B recognizer, 27B LLM, and 3B voice decoder further confirms positive source transfer on speech inpainting, controlled TTS, and text planning while indicating that unconstrained open-ended S2S benefits from bidirectional closed-loop coupling (subspace codebook, per-emotion, and stress-test breakdowns appear in Appendix~\ref{app:exp_harness}).

\begin{table}[htbp]
  \centering
  \BenchmarkTableFont
  \caption{\textbf{Unified \texttt{DuoCodec} evaluation against \texttt{EditX-3B} and \texttt{Chimera-130B}.} \texttt{Chimera-130B} is a 130B monolith built on Step-Audio~\cite{huang2025step} over \texttt{DuoCodec} with unified speech-editing adaptation (without dialogue fine-tuning). Bridging our frozen 27B reasoning anchor with a frozen 3B voice specialist eliminates monolithic planning drift to achieve lower perplexity (PPL $\downarrow$) on multi-turn S2S dialogue and all four unconditioned zero-text continuation benchmarks.}
  \label{tab:exp_harness_130b}
  \begingroup
  \fontsize{8}{9.7}\selectfont
  \setlength{\tabcolsep}{3.2pt}
  \renewcommand{\arraystretch}{1.15}
  \resizebox{\linewidth}{!}{%
  \begin{NiceTabular}{@{}>{\raggedright\arraybackslash}p{158pt}cccccccc@{}}
  \CodeBefore
    \rowcolor{benchmarktype}{3}
    \rowcolor{benchmarktype}{8}
    \rowcolor{benchmarkpurple}{11}
  \Body
  \toprule
  & & \multicolumn{3}{c}{\textbf{Multi-Turn \texttt{S2S Dialog} (PPL $\downarrow$)}} & \multicolumn{4}{c}{\textbf{Zero-Text Speech Continuation (PPL $\downarrow$)}} \\
  \cmidrule(lr){3-5}\cmidrule(lr){6-9}
  \textbf{Model} & \BenchHead{Active} & \BenchHead{Plan} & \BenchHead{Audio} & \BenchHead{Joint\\ELBO} & \BenchHead{\texttt{0-Text}\\\texttt{S2S}} & \BenchHead{\texttt{Roll-EN}\\\texttt{0-T}} & \BenchHead{\texttt{Roll-ZH}\\\texttt{0-T}} & \BenchHead{\texttt{EmoVoice-7}} \\
  \midrule
  \multicolumn{9}{@{}l}{\hspace{0.4em}\strut\textbf{Standalone Frozen Speech Specialist \& Native Multimodal Monoliths}} \\
  EditX-3B\hspace{0.35em}\cite{yan2025step} & 3B & -- & 6.55 & -- & 7.42 & 11.63 & 9.79 & 5.97 \\
  Chimera-130B (Direct S2S)\hspace{0.35em}\cite{huang2025step} & 130B & -- & 5.58 & 5.58 & 10.39 & 17.66 & 12.88 & 7.17 \\
  Chimera-130B (+Oracle Speaker Emb.) & 130B & -- & -- & -- & \textbf{5.28} & 11.93 & 10.01 & \textbf{4.80} \\
  Chimera-130B (Text-CoT S2S)\hspace{0.35em}\cite{huang2025step} & 130B & 129.02 & \textbf{3.41} & 5.63 & -- & -- & -- & -- \\
  \addlinespace[2pt]
  \multicolumn{9}{@{}l}{\hspace{0.4em}\strut\textbf{Differentiable Latent Bridging of Frozen Reasoning and Voice Specialists (Ours)}} \\
  Skydive Duo (Blind-30B, w/o Plan) & 30B & -- & 5.95 & -- & -- & -- & -- & -- \\
  Skydive Duo (Free E2E, Zero Oracle) & 30B & -- & 5.78 & -- & -- & -- & -- & -- \\
  Skydive Duo (27B Brain + 3B Voice) & 30B & \textbf{5.44} & 3.49 & \textbf{4.04} & 5.52 & \textbf{8.96} & \textbf{8.47} & 5.16 \\
  \bottomrule
  \end{NiceTabular}%
  }
  \endgroup
\end{table}

\begin{duonote}
\textbf{\textit{Finding 3:}} Continuous \texttt{L1}-to-\texttt{L2} latent bridges answer unseen spoken queries even when listening-stream text emission is shut off completely, while bridging frozen 27B reasoning and 3B speech experts surpasses \texttt{Chimera-130B} on multi-turn dialogue (4.04 vs.\ 5.58 joint perplexity) and zero-text continuation (5.52 vs.\ 10.39 perplexity) by avoiding monolithic text-planning degradation.
\end{duonote}

That continuous latent bridges preserve full reasoning fidelity while composing compact speech specialists motivates testing whether the exact same latent bridging generalizes to visual and visuomotor organs beyond speech.

\renewcommand{\topfraction}{0.85}
\renewcommand{\textfraction}{0.10}
\subsection{Beyond Speech: Visual World Streams and Action Policies}
\label{sec:exp_beyond}

\begin{figure}[t!]
  \centering
  \includegraphics[width=\textwidth]{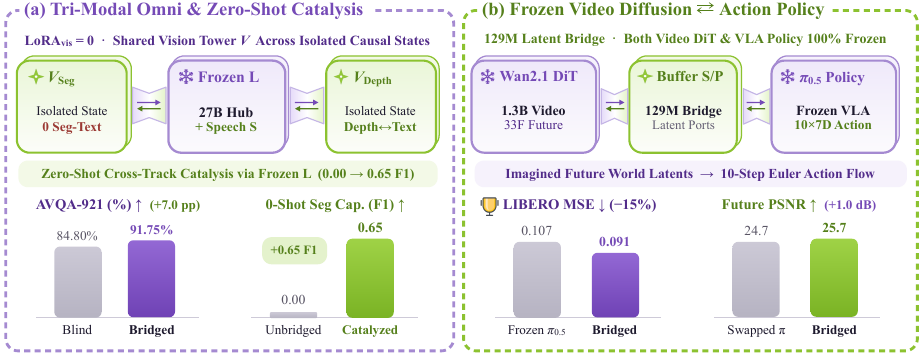}
  \caption{\textbf{Generalizing differentiable latent bridging beyond speech.} \textbf{(a)} With zero visual LoRA ($\mathrm{LoRA}_{\text{vis}} = 0$), bridging state-isolated vision streams ($V_{\text{Seg}}, V_{\text{Depth}}$) and speech onto the frozen 27B LLM reaches 91.75\% accuracy ($\uparrow$) on \texttt{AVQA-921} ($+7.0$\,pp over the blind LLM) and zero-shot catalyzes segmentation captioning (0.00 to 0.65 F1 $\uparrow$) from depth-only text supervision. \textbf{(b)} A 129M latent bridge (\texttt{Buffer S/P}) couples a frozen \texttt{Wan2.1} (1.3B) video diffusion model with a 100\% frozen $\pi_{0.5}$ VLA policy, cutting \texttt{LIBERO} action-flow MSE ($\downarrow$) by 15.0\% (0.107 to 0.091) while raising future-frame PSNR ($\uparrow$) to 25.7\,dB.}\label{fig:disc_crossmodal}
\end{figure}

\paragraph{Zero-LoRA Audio-Visual Reasoning and Cross-Track Catalysis.}
Wiring a trainable vision tower $V$ alongside speech tower $S$ onto the frozen 27B anchor with zero visual LoRA ($\mathrm{LoRA}_{\text{vis}} = 0$) reaches 91.75\% on \texttt{AVQA-921} (Figure~\ref{fig:disc_crossmodal}a and Table~\ref{tab:exp_visual_catalysis}a), matching LoRA-adapted fusion without adding any backbone adapter weights. Reusing that single vision tower across state-isolated segmentation and depth streams ($V_{\text{Seg}} \leftrightarrow L \leftrightarrow V_{\text{Depth}}$) on \texttt{BDD100K}~\cite{yu2020bdd100k} further reveals cross-track semantic catalysis (Table~\ref{tab:exp_visual_catalysis}b): even with zero segmentation-text pairs, locking both visual streams to the frozen language hub transfers depth-stream text supervision to unlock 0.65 F1 zero-shot segmentation captioning alongside lower multi-frame rollout depth error.

\paragraph{Latent Buffer Coupling of Frozen Video Diffusion and Action Policies.}
Extending latent bridging from token-locked autoregression to iterative denoising experts, Table~\ref{tab:exp_wanpi} and Figure~\ref{fig:disc_crossmodal}b evaluate our 129M \texttt{Buffer S/P} bridge coupling a frozen \texttt{Wan2.1}~\cite{wan2025wan} video diffusion model with a 100\% frozen $\pi_{0.5}$~\cite{intelligence2025pi_} VLA action policy on \texttt{LIBERO}~\cite{liu2023libero}. Injecting condensed future-world diffusion latents directly into the policy's Euler flow-matching blocks reduces open-loop trajectory MSE by 15.0\% over muting the world bridge while outperforming permuted world conditioning, and bidirectionally improves action-conditioned future-frame synthesis to 25.68\,dB PSNR without decoding intermediate pixels or text (multi-arm catalysis and dual-view interventions appear in Appendix~\ref{app:exp_crossmodal}).

\begin{table}[t!]
  \centering
  \BenchmarkTableFont
  \begin{minipage}[t]{0.488\textwidth}
    \centering
    \caption{\textbf{Tri-modal reasoning and zero-shot visual catalysis.} Bridging vision and speech onto our frozen 27B LLM improves \texttt{AVQA-921} accuracy ($\uparrow$) without visual LoRA and catalyzes segmentation captioning (F1 $\uparrow$) from depth-only text supervision on \texttt{BDD100K}~\cite{yu2020bdd100k}.}
    \label{tab:exp_visual_catalysis}
    \begingroup
    \fontsize{8}{9.7}\selectfont
    \setlength{\tabcolsep}{3pt}
    \renewcommand{\arraystretch}{1.15}
    \resizebox{\linewidth}{!}{%
    \begin{NiceTabular}{@{}>{\raggedright\arraybackslash}p{126pt}ccc@{}}
    \CodeBefore
      \rowcolor{benchmarktype}{2}
      \rowcolor{benchmarkpurple}{5}
      \rowcolor{benchmarktype}{7}
      \rowcolor{benchmarkpurple}{10}
    \Body
    \toprule
    \textbf{Frozen-27B Visual Circuit} & \BenchHead{AVQA\\$\uparrow$} & \BenchHead{Audio-Off\\$\uparrow$} & \BenchHead{Vis.\\LoRA} \\
    \midrule
    \multicolumn{4}{@{}l}{\hspace{0.4em}\strut\textbf{(a) Tri-Modal Omni Understanding (\texttt{AVQA-921})}} \\
    Frozen 27B Blind Ref. & 84.80\% & -- & 0M \\
    Skydive Duo + $V$ ($\mathrm{LoRA}_{\text{vis}}{=}16$) & \textbf{91.86\%} & 74.48\% & 34.6M \\
    Skydive Duo + $V$ ($\mathrm{LoRA}_{\text{vis}}{=}0$) & 91.75\% & \textbf{77.52\%} & 0M \\
    \midrule
    \textbf{Multi-Track Stream ($V_{\text{Seg}}, V_{\text{Depth}}$)} & \BenchHead{Seg F1\\$\uparrow$} & \BenchHead{12F mIoU\\$\uparrow$} & \BenchHead{dMAE\\$\downarrow$} \\
    \midrule
    \multicolumn{4}{@{}l}{\hspace{0.4em}\strut\textbf{(b) Zero-Shot Catalysis (\texttt{0 Seg-Text}, $\mathrm{LoRA}_{\text{vis}}{=}0$)}} \\
    Copy-Last Frame Baseline & -- & \textbf{0.277} & 0.202 \\
    Unbridged Visual Tracks & 0.00 & 0.268 & 0.147 \\
    Depth-Only Hub Loop & \textbf{0.65} & 0.275 & \textbf{0.145} \\
    \bottomrule
    \end{NiceTabular}%
    }
    \endgroup
  \end{minipage}
  \hfill
  \begin{minipage}[t]{0.488\textwidth}
    \centering
    \caption{\textbf{Bridging frozen video diffusion and action policies on \texttt{LIBERO}~\cite{liu2023libero}.} Coupling frozen \texttt{Wan2.1} (1.3B) and a 100\% frozen $\pi_{0.5}$ VLA policy via our 129M \texttt{Buffer S/P} lowers open-loop action ODE MSE ($\downarrow$) and improves imagined 25-step future-frame PSNR ($\uparrow$).}
    \label{tab:exp_wanpi}
    \begingroup
    \fontsize{8}{9.7}\selectfont
    \setlength{\tabcolsep}{3pt}
    \renewcommand{\arraystretch}{1.15}
    \resizebox{\linewidth}{!}{%
    \begin{NiceTabular}{@{}>{\raggedright\arraybackslash}p{126pt}ccc@{}}
    \CodeBefore
      \rowcolor{benchmarktype}{2}
      \rowcolor{benchmarkpurple}{8,9}
    \Body
    \toprule
    \textbf{World--Action Circuit} & \BenchHead{ODE MSE\\$\downarrow$} & \BenchHead{Gripper\\$\uparrow$} & \BenchHead{PSNR\\$\uparrow$} \\
    \midrule
    \multicolumn{4}{@{}l}{\hspace{0.4em}\strut\textbf{Frozen \texttt{Wan2.1} DiT $\leftrightarrow$ 100\% Frozen $\pi_{0.5}$ VLA}} \\
    Native Frozen $\pi_{0.5}$\hspace{0.35em}\cite{intelligence2025pi_} & 0.6206 & 58.20\% & -- \\
    Copy-First Video Frame & -- & -- & 18.33\,dB \\
    Mismatched Action Cond. & -- & -- & 16.74\,dB \\
    Swapped World / $\pi_{0.5}$ Cond. & 0.1224 & 93.28\% & 24.70\,dB \\
    World Bridge Muted & 0.1068 & 93.28\% & -- \\
    Bridged (\texttt{Wan2.1} $\leftrightarrow$ $\pi_{0.5}$) & 0.0930 & 94.57\% & 24.13\,dB \\
    Bridged (+World/Act CFG) & \textbf{0.0908} & \textbf{94.88\%} & \textbf{25.68\,dB} \\
    \bottomrule
    \end{NiceTabular}%
    }
    \endgroup
  \end{minipage}
\end{table}

\begin{duonote}
\textbf{\textit{Finding 4:}} Without any visual LoRA, the same frozen-LM latent bridge reaches 91.75\% on \texttt{AVQA-921}, zero-shot catalyzes unsupervised segmentation captions from depth-only text supervision (0.65 vs.\ 0.00 F1), and bridges a frozen \texttt{Wan2.1} video diffusion model with a 100\% frozen \texttt{pi0.5} VLA policy to cut \texttt{LIBERO} action error by 15.0\%.
\end{duonote}

\subsection{Discussion}
\label{sec:exp_discussion}

\paragraph{Composable World-Action Circuits: A Diffusion-Policy Bridging Hypothesis.}
Across speech, vision, and embodied control, our findings challenge the assumption that one autoregressive trunk must swallow every sensory and generative modality. Symbolic planning, 3D spatiotemporal video diffusion~\cite{wan2025wan,wang2026openwam,you2026affordancewam}, reactive manipulation and driving policies~\cite{intelligence2025pi_,zhou2026roboaware,ye2026augustus}, and whole-body loco-manipulation~\cite{wu2026sugar} rely on distinct inductive biases and schedules: forcing a single mutable trunk to absorb raw continuous signals degrades deliberative planning (Table~\ref{tab:exp_harness_130b}), whereas discrete prompt and agent harnesses~\cite{khattab2023dspy,yuksekgonul2024textgrad} strip continuous state and sever gradients. Viewed as a systems paradigm, differentiable latent bridging elevates discrete wrappers into a \emph{differentiable latent harness}: \emph{we hypothesize that physical and conversational intelligence is naturally structured as a differentiable neural circuit that decouples deliberative System~2 reasoning anchors from continuous System~1 perceptual, world-diffusion, and action-policy specialists~\cite{yu2026groundingpi}, exchanging latent states and exact input gradients across lightweight ports.} Because our \texttt{Wan2.1} $\leftrightarrow$ $\pi_{0.5}$ study evaluates offline open-loop trajectory error and future-frame synthesis, extending these latent ports to closed-loop robotic rollouts remains a key next step.

\begin{duonote}
\textbf{\textit{Takeaway 3 (The Differentiable Latent Harness):}} Replacing monolithic swallowing and discrete text wrappers with a differentiable latent harness preserves reasoning priors, continuous semantic bandwidth, and exact end-to-end gradients across frozen layers, enabling compact bridged specialists to surpass monolithic scale.
\end{duonote}

\paragraph{Growable Multi-Sensory Organisms: An Anchored RSI Hypothesis.}
Viewing frozen-backbone bridging across speech, multi-track vision, and world-action circuits together points toward an evolutionary blueprint for scaling foundation models. Biological nervous systems do not erase conserved cortical circuits whenever a lineage acquires a sharper sensory receptor or motor reflex, because stable neural anchors coordinate newly grown peripheral organs along shared pathways. As frontier RL-trained language trunks accumulate massive post-training investment while specialized perceptual organs advance rapidly (including flash-speed spatial grounding~\cite{yu2026groundanything} and active foveated perception~\cite{wei2026zoomlynx}), full-backbone multimodal retraining grows increasingly fragile. Whereas current recursive self-improvement (RSI) frameworks~\cite{zelikman2023self,zhang2026darwin} and self-evolving embodied roadmaps~\cite{huang2026levels,yang2026towards} evolve discrete code or prompts around fixed neural capacity, \emph{we hypothesize that treating validated backbones as drift-free evolutionary anchors enables architectural RSI via anchored next-organ prediction: an autonomous agent diagnosing perceptual or control saturation can synthesize, attach, and differentiably bridge a new specialist organ on demand without regressing prior intelligence.}

\begin{duonote}
\textbf{\textit{Takeaway 4 (Growable Circuits and Next-Organ Prediction for RSI):}} Treating validated models as frozen evolutionary anchors while wiring new sensory, world-diffusion, and action organs onto a shared latent harness turns static networks into growable neural circuits, pointing beyond fixed-backbone next-token prediction toward anchored \emph{next-organ prediction} for recursive self-improvement (RSI).
\end{duonote}

\section{Conclusion}
\label{sec:conclusion}

We introduced \textbf{Skydive Duo}, a differentiable latent bridging framework for drift-free multimodality and full-duplex speech beyond raw token swallowing and discrete text relays. Pairing phase-aware perceptual and generative boundaries with layer-wise low-rank \texttt{CrossLink} projections endows frozen dense and Mixture-of-Experts LLMs with unified speech understanding and synthesis at zero text-path drift. Unfolding one frozen LLM and one shared speech tower across dual causal histories (\texttt{Duo}) nearly halves trainable duplex parameters for real-time listening, silent reasoning, and instant barge-in pivoting. Routing continuous semantics across frozen layers lets compact bridged experts surpass a massive monolith, extends to zero-LoRA visual catalysis and diffusion-policy circuits, and elevates discrete wrappers into a differentiable latent harness for growable organisms and anchored RSI as closed-loop control is explored next.

\subsection*{AI Use Statement}
In this work, we used generative AI tools to assist with code development, polish the manuscript prose, and refine schematic figures. We did not use generative AI tools to originate the core research ideas or architectural methodology, to design or fabricate experimental results, or to draw scientific conclusions. All AI-assisted code, text, and visual materials were manually inspected and verified by the authors. We take full responsibility for the final content of this paper, including all mathematical formulations, empirical claims, code implementations, and figures.

\subsection*{Ethics Statement}
This work does not involve human-subject studies or crowd-sourced human evaluations. All speech, audio-visual, multi-track video, and robotic manipulation benchmarks evaluated in this study were obtained from publicly available or appropriately licensed research sources in accordance with their respective terms and licenses. Visuomotor policy coupling was evaluated strictly offline on \texttt{LIBERO} without deploying physical robots in real-world environments. We recognize that controllable speech synthesis, speaker-conditioned voice generation, and low-latency full-duplex spoken agents carry potential dual-use risks, including unauthorized voice impersonation or deceptive audio interaction. \textbf{Skydive Duo} is developed purely for academic research on drift-free multimodal bridging and real-time spoken dialogue architectures rather than commercial deployment. Any real-world application of voice-generation or embodied control systems should incorporate explicit speaker consent, audio provenance or watermarking safeguards, safety evaluation, and human oversight. The authors declare no conflicts of interest.

\subsection*{Reproducibility Statement}
We will publicly release the code, bridge checkpoints, companion codec weights, and evaluation scripts for \textbf{Skydive Duo} on our primary \texttt{Qwen3.8-27B} language anchor to support systematic and reproducible evaluation. The release will include configuration files, streaming full-duplex inference kernels, and standardized benchmark scoring pipelines. Exact layer-wise \texttt{CrossLink} formulations across hybrid attention and recurrent blocks, symmetric dual-history \texttt{Duo} coupling, groupwise quantized execution, \texttt{DuoCodec} subspace schedules, hysteresis vocalization gating, state-isolated visual routing, and \texttt{Buffer S/P} world-guidance equations are detailed in Appendix~\ref{app:arch_codec}. Optimization hyperparameters, zero-initialized bridge ports, channel-symmetric duplex weighting, round-trip speech and real-time serving metrics, Joint Variational ELBO normalization, and vocabulary-leakage calibration protocols are specified in Appendix~\ref{app:train_eval}. Complete per-subset multilingual ASR, bilingual emotion recognition, spoken tool-use decompositions, eight-head generative boundary ablations, residual codebook sweeps, full-duplex kernel scaling, acoustic robustness diagnostics, seven-emotion continuation results, and multi-arm visual-catalysis and dual-view world-action interventions are provided in Appendices~\ref{app:exp_mot} through~\ref{app:exp_crossmodal}.

\subsection*{Research Scope, Data Use, and Institutional Disclaimer}
This work originated from exploratory academic research undertaken by the project leader Qize Yu during their internship at XPeng Inc. The project was conducted exclusively for scientific investigation and academic publication and does not involve commercial applications, product development, or commercial deployment. All data used in this project were used solely for academic research and maintained under strict segregation from the company's commercial model development and deployment activities. No project data were used to train, fine-tune, evaluate, or otherwise support commercial models, products, or services. Internal legal review of the research materials was completed on December 16, 2026. This work neither uses nor discloses business data containing users' private or personally identifiable information. The research-only scope described here does not modify or supersede the applicable terms and licenses of the source datasets and pretrained models.

The views, methods, findings, and conclusions presented in this paper are those of the authors and do not represent the official positions, technical direction, product roadmap, or commercial commitments of XPeng Inc. The company's support for this research should not be construed as endorsement of any commercial application. Neither the research findings nor their publication constitute a claim of readiness, safety, or suitability for commercial deployment.

\FloatBarrier
\bibliographystyle{unsrtnat}
\bibliography{main}

\clearpage
\beginappendix
\suppressfloats[t]
\setlength{\parskip}{4pt plus 0.5pt minus 0.5pt}
\label{app:appendix}
\ifdefined\BenchmarkTableFont\else
\newcommand{\BenchmarkTableFont}{\normalfont}
\newcommand{\BenchHead}[1]{\begin{tabular}{@{}c@{}}#1\end{tabular}}
\colorlet{benchmarktype}{black!8}
\definecolor{benchmarkpurple}{HTML}{F5F1FA}
\definecolor{benchmarkgreen}{HTML}{F0F3E8}
\fi

\setlength{\parskip}{3.0pt plus 0.5pt minus 0.5pt}

\section{Architectural Formulations and Interface Specifications}
\label{app:arch_codec}

\subsection{Layer-Wise \texttt{CrossLink} Ports and Groupwise Quantized Execution}

\paragraph{Hybrid Attention and Recurrent Mixer Coupling.}
Our primary 27B anchor uses the 64-layer frozen language trunk of \texttt{Qwen3.8-27B} ($26.9$B parameters excluding its native vision encoder, $d_L = 5{,}120$), interleaving 48 gated delta linear-attention~\cite{yang2025gated} and 16 full causal self-attention layers (3:1) beside trainable speech tower $S$ ($d_S = 1{,}536$); our 313B-MoE anchor uses the frozen sparse MoE trunk of \texttt{GLM-5.3-Flash}~\cite{zeng2026glm} ($313.2$B total / $16.0$B active parameters excluding auxiliary heads). Let $n_L \in \mathbb{R}^{d_L}$ and $n_S \in \mathbb{R}^{d_S}$ denote pre-normalized hidden states at block $l \in \{1, \dots, 64\}$. On full self-attention blocks, grouped low-rank \texttt{CrossLink} projections of bottleneck rank $r_{S \leftrightarrow L} = 64$ inject additive residuals into query, key, and value projections as defined in Equation~\ref{eq:crosslink}. On gated delta linear-attention blocks, a shared rank-$r_{S \leftrightarrow L}$ down-projection $A_{\text{mix}} \in \mathbb{R}^{r_{S \leftrightarrow L} \times d_S}$ and grouped up-projections $(B_{qkv}, B_z)$ couple the recurrent feature and output-gate channels, while dedicated linear ports $(U_a, U_b)$ modulate the scalar decay and update gates $(a_L, b_L)$ in single-precision arithmetic:
\begin{equation}
\begin{gathered}
u_{qkv,L} = W_{qkv} n_L + \mu B_{qkv}(A_{\text{mix}} n_S), \qquad z_L = W_z n_L + \mu B_z(A_{\text{mix}} n_S), \\
a_L = W_a n_L + \mu U_a n_S, \qquad b_L = W_b n_L + \mu U_b n_S,
\end{gathered}
\label{eq:supp_gdn}
\end{equation}
where $\mu \in \{0, 1\}$ is the modality-active routing indicator ($\mu = 0$ on pure text prefill and pure text generation, guaranteeing $\Delta_{\max} = 0.0$). At the post-mixer projection and the gated SwiGLU feed-forward block, \texttt{CrossLink} injects analogous rank-$64$ cross-tower increments alongside a rank-$16$ modality-gated language residual that vanishes identically when $\mu = 0$.

\paragraph{Symmetric Inter-History Coupling in \texttt{Duo}.}
When unfolding the bridged $(L, S)$ unit into the four streams $(S_1, L_1, L_2, S_2)$ of Equation~\ref{eq:duo_symmetry}, $L_1$ and $L_2$ execute as two state-isolated batch trajectories over the identical frozen backbone $\Theta_L^{\star}$ without exchanging key-value or recurrent caches. At every block $l$, let $(y_{L_1}, y_{L_2})$ denote mixer outputs and $(\tilde{n}_{L_1}, \tilde{n}_{L_2})$ denote post-attention normalized states. Symmetric inter-history exchange applies the same shared rank-$128$ factors $(A_{\text{sym}}, B_{\text{sym}})$ in both directions:
\begin{equation}
\begin{gathered}
\Delta h_{L_1 \leftarrow L_2}^{\text{mix}} = \alpha_{2 \to 1} B_{\text{sym}}^{\text{mix}}\!\left(A_{\text{sym}}^{\text{mix}} y_{L_2}\right), \qquad
\Delta h_{L_2 \leftarrow L_1}^{\text{mix}} = \alpha_{1 \to 2} B_{\text{sym}}^{\text{mix}}\!\left(A_{\text{sym}}^{\text{mix}} y_{L_1}\right), \\
\Delta g_{L_1 \leftarrow L_2}^{\text{ffn}} = \alpha_{2 \to 1} B_{\text{sym}, g}^{\text{ffn}}\!\left(A_{\text{sym}}^{\text{ffn}} \tilde{n}_{L_2}\right), \qquad
\Delta u_{L_1 \leftarrow L_2}^{\text{ffn}} = \alpha_{2 \to 1} B_{\text{sym}, u}^{\text{ffn}}\!\left(A_{\text{sym}}^{\text{ffn}} \tilde{n}_{L_2}\right),
\end{gathered}
\label{eq:supp_sym}
\end{equation}
with symmetric feed-forward gate, up-projection, and down-projection terms for $L_2 \leftarrow L_1$, where directional masks $(\alpha_{1 \to 2}, \alpha_{2 \to 1}) \in \{0, 1\}^2$ enable exact inference-time causal cut interventions ($\alpha_{1 \to 2} = 0$ in Figure~\ref{fig:exp_harness}a).

\paragraph{Signed Orthogonal Pre-Rotation and Nested Groupwise Quantization.}
To support low-bit execution while preserving continuous gradient flow during adaptation, speech-tower projections and quantized frozen-backbone projections partition each input vector into contiguous groups of $G = 128$ channels, apply a deterministic layer-seeded signed orthogonal transform $R_l$, and project master weights onto a nested $b$-bit codebook ($b \in \{2, 8\}$, retaining $8$-bit precision floors on mixer output projections and recurrent decay gates). Forward activations and backward input-activation Jacobians therefore traverse the exact quantized operators deployed at serving time.

\subsection{\texttt{DuoCodec} Factorization, Hysteresis Gating, and Specialist Anchors}

\paragraph{Interleaved and Grouped \texttt{DuoCodec} Schedules.}
\texttt{DuoCodec} maps $24\text{\,kHz}$ mono speech into a unified discrete vocabulary of $|\mathcal{V}_{\text{codec}}| = 5{,}120$ entries partitioned into a coarse linguistic-semantic subspace $\mathcal{V}_{\text{sem}} = \{0, \dots, 1023\}$ ($1{,}024$ codes) and a fine acoustic subspace $\mathcal{V}_{\text{aco}} = \{1024, \dots, 5119\}$ ($4{,}096$ codes). In the $41.7\text{\,Hz}$ full-resolution schedule (\texttt{Skydive Duo-27B} and \texttt{Duo}), every $\Delta T = 120\text{\,ms}$ lockstep tick spans $M = 5$ causal slots ($\Delta\tau = 24\text{\,ms}$ per slot), ordered as two semantic slots $(c_{t,1}, c_{t,2}) \in \mathcal{V}_{\text{sem}}^2$ followed by three acoustic slots $(c_{t,3}, c_{t,4}, c_{t,5}) \in \mathcal{V}_{\text{aco}}^3$. Each committed code $c_{t,m}$ is embedded together with a learned phase embedding $e_{\text{phase}}(m)$ and fed back into the subsequent slot. In the $12.5\text{\,Hz}$ high-throughput schedule (\texttt{Skydive Duo-27B-Fast}), each $80\text{\,ms}$ frame emits an ordered pair of fine acoustic codes $(\tilde{c}_{t,1}, \tilde{c}_{t,2}) \in \{0, \dots, 4095\}^2$, where the top concatenated state $[h_L^{(D)} \parallel h_S^{(D)}]$ predicts $\tilde{c}_{t,1}$ and a lightweight recurrent depth head conditioned on $\tilde{c}_{t,1}$ predicts $\tilde{c}_{t,2}$.

\paragraph{Hysteresis Vocalization Gating and Sparse Voice-Specialist Anchors.}
In full-duplex \texttt{Duo}, the streaming causal encoder (\texttt{AuT}, $24$ transformer blocks processing $16\text{\,kHz}$ audio in $1{,}920$-sample, $120\text{\,ms}$ increments) supplies one $2{,}048$-dimensional acoustic frame per tick to $S_1$. At slot phase $m = 0$ of each tick, $L_2$ evaluates the vocalization probability $g_t = \sigma(w_g^\top h_{L_2, t, 0})$. Streaming inference applies a hysteresis threshold with turn-on threshold $\tau_{\text{on}} = 0.55$ and hold threshold $\tau_{\text{off}} = 0.35$: active ticks emit five \texttt{DuoCodec} codes, whereas muted ticks emit zero external audio and feed a learned silent-control embedding into $S_2$ while advancing all four causal caches uninterrupted. When bridging our frozen $27\text{B}$ dialogue trunk ($64$ layers, width $5{,}120$) onto the external frozen $3\text{B}$ voice decoder ($32$ layers, width $3{,}072$, total vocabulary $74{,}752$) in Section~\ref{sec:exp_harness}, $16$ evenly spaced language anchor layers $l \in \{3, 7, \dots, 63\}$ couple into odd voice-decoder layers $\{1, 3, \dots, 31\}$ via rank-$256$ projections across attention and feed-forward ports (with rank-$128$ and rank-$192$ listening bridges over $240\text{\,ms}$ grouped acoustic frames and a $192$-dimensional speaker-conditioning head at the first anchor, advancing up to two text-plan tokens per ten-code synthesis block).

\subsection{State-Isolated Visual Streams and World-to-Policy Buffer Ports}

\paragraph{Block-Causal Multi-Track Visual Hub.}
For multi-track visual catalysis (Section~\ref{sec:exp_beyond}), a linear visual projector ($5{,}120 \to 1{,}536$) maps spatial tokens into a shared trainable vision tower $V$ ($d_V = 1{,}536$, $\mathrm{LoRA}_{\text{vis}} = 0$). Each video frame in segmentation stream $V_{\text{Seg}}$ and depth stream $V_{\text{Depth}}$ is serialized as a start marker followed by a $9 \times 16 = 144$ row-major discrete code grid. Within $V$, block-diagonal causal masks isolate $V_{\text{Seg}}$ from $V_{\text{Depth}}$ completely so neither visual stream attends directly to the other, whereas the frozen 27B language hub $L$ reads the interleaved sequence across rank-$64$ \texttt{CrossLink} ports, forcing all cross-track semantic transfer to route through frozen linguistic representations.

\begin{table}[htbp]
  \centering
  \BenchmarkTableFont
  \caption{\textbf{Architectural specifications across Skydive Duo circuits.} All primary language and video-diffusion backbones remain frozen without weight merging, and the $\pi_{0.5}$ VLA policy remains 100\% frozen.}
  \label{tab:supp_arch}
  \begingroup
  \fontsize{8}{9.7}\selectfont
  \setlength{\tabcolsep}{4pt}
  \renewcommand{\arraystretch}{1.15}
  \resizebox{\linewidth}{!}{%
  \begin{tabular}{@{}llccc@{}}
  \toprule
  \textbf{Circuit Configuration} & \textbf{Frozen Anchor(s)} & \textbf{Bridged Organ(s)} & \textbf{Bridge Topology \& Rank} & \textbf{Clock / Schedule} \\
  \midrule
  Skydive Duo-27B & 27B LLM ($D{=}64, d_L{=}5120$) & Causal \texttt{AuT} + Speech $S$ ($d_S{=}1536$) & Layer-wise \texttt{CrossLink}, $r{=}64$ & 41.7\,Hz ($5{\times}24$\,ms) \\
  Skydive Duo-27B-Fast & 27B LLM ($D{=}64, d_L{=}5120$) & Causal \texttt{AuT} + Speech $S$ + 2-Code Head & Layer-wise \texttt{CrossLink}, $r{=}64$ & 12.5\,Hz ($80$\,ms pairs) \\
  Skydive Duo-313B-MoE & 313B-MoE ($16.0$B active) & Causal \texttt{AuT} + Speech $S$ & Layer-wise \texttt{CrossLink}, $r{=}64$ & 12.5\,Hz / 41.7\,Hz \\
  Symmetric Duplex (\texttt{Duo}) & 1 Frozen 27B ($L_1, L_2$) & 1 Shared Speech $S$ ($S_1, S_2$, 2.56B) & $S{\leftrightarrow}L$ ($r{=}64$), $L_1{\leftrightarrow}L_2$ ($r{=}128$) & 120\,ms lockstep ticks \\
  Bridged 27B + 3B Voice & 27B LLM + 3B Voice ($D_V{=}32$) & Listening Tower + 16 Sparse Anchors & $r{\in}\{128, 192\}$ listen, $r{=}256$ voice & 10 codes / 2 plan slots \\
  Multi-Track Visual Hub & 27B LLM ($\mathrm{LoRA}_{\text{vis}}{=}0$) & Shared Vision $V$ ($V_{\text{Seg}}, V_{\text{Depth}}$) & Layer-wise \texttt{CrossLink}, $r{=}64$ & $9{\times}16$ grid / frame \\
  Diffusion--Policy Circuit & \texttt{Wan2.1} (1.3B) + $\pi_{0.5}$ VLA & 18-Layer \texttt{Buffer S/P} ($128.8$M, $d_P{=}512$) & 336 world tokens + zero-init write & 10-step Euler ODE \\
  \bottomrule
  \end{tabular}%
  }
  \endgroup
\end{table}

\paragraph{Spatiotemporal World Pooling and \texttt{Buffer S/P} Flow Guidance.}
To couple the frozen \texttt{Wan2.1} video diffusion model with the frozen $\pi_{0.5}$ flow-matching action expert ($18$ layers, width $d_E = 1{,}024$, action horizon $H = 10$), we first run a detached four-step world rollout from the current observation, robot proprioception $s \in \mathbb{R}^8$, and language prompt to produce $T_{\text{lat}} = 9$ spatiotemporal latent frames ($33$ video frames). Spatial average pooling condenses final world states into $336$ conditioning tokens of width $d_P = 512$: $64$ global bridge slots, $9 \times 16 = 144$ pooled frame tokens, and $8 \times 16 = 128$ temporal latent-difference tokens relative to the initial frame, augmented with learned modality-type, temporal, and spatial embeddings to form $C_W \in \mathbb{R}^{336 \times d_P}$. Across each of the $18$ denoising blocks, let $x_E^{(l)} \in \mathbb{R}^{H \times d_E}$ denote the frozen action expert's hidden state and $p^{(l)} \in \mathbb{R}^{H \times d_P}$ denote the trainable policy-buffer state conditioned on sinusoidal flow time $\tau \in [0, 1]$ and robot state $s$. Each \texttt{Buffer S/P} block reads $x_E^{(l)}$, attends to $C_W$ prepended with a learned null key-value vector $c_{\varnothing}$ under binary validity mask $m_W \in \{0, 1\}$, applies timestep-modulated adaptive RMS normalization, and writes back to the frozen expert through a zero-initialized projection $B_{P \to E} \in \mathbb{R}^{d_E \times d_P}$:
\begin{equation}
\begin{gathered}
\tilde{p}^{(l)} = p^{(l)} + A_{E \to P}\,\mathrm{RMSNorm}\!\left(x_E^{(l)}\right), \qquad
\hat{p}^{(l)} = \tilde{p}^{(l)} + \mathrm{CrossAttn}\!\left(\tilde{p}^{(l)}, \left[c_{\varnothing} \parallel C_W\right], m_W\right), \\
p^{(l+1)} = \mathrm{AdaFFN}\!\left(\mathrm{AdaSelfAttn}\!\left(\hat{p}^{(l)}, \tau, s\right), \tau, s\right), \qquad
x_E^{(l)} \leftarrow x_E^{(l)} + B_{P \to E}\,\mathrm{RMSNorm}\!\left(p^{(l+1)}\right).
\end{gathered}
\label{eq:supp_wanpi}
\end{equation}
During $10$-step Euler integration from $\tau = 1$ to $\tau = 0$, evaluating the frozen velocity head with $m_W = 1$ ($v_{\text{world}}$) and $m_W = 0$ ($v_{\varnothing}$) enables classifier-free world guidance $v_{\text{CFG}} = v_{\varnothing} + \gamma (v_{\text{world}} - v_{\varnothing})$ with guidance scale $\gamma = 1.5$ (Table~\ref{tab:supp_arch}).

\FloatBarrier
\section{Optimization Settings and Evaluation Protocols}
\label{app:train_eval}

\subsection{Optimization Hyperparameters}

Table~\ref{tab:supp_optim} summarizes the optimization hyperparameters shared across our speech, full-duplex, visual-catalysis, and diffusion-policy adaptation stages. Trainable parameters are optimized with AdamW~\cite{loshchilov2017decoupled} using mixed-precision \texttt{BF16} forward-backward execution, \texttt{FP32} master-weight accumulation, cosine learning-rate decay following linear warmup, and global gradient-norm clipping at $1.0$. Every \texttt{CrossLink} up-projection $B_{\cdot}$ and \texttt{Buffer S/P} write-back matrix $B_{P \to E}$ is initialized identically to zero so that bridged circuits begin from the exact functional behavior of their frozen anchors. In full-duplex lockstep optimization (Equation~\ref{eq:duo_loss}), the two speaker channels are randomly swapped with $50\%$ probability to match the parameter symmetry of Equation~\ref{eq:duo_symmetry}, while vocalization-gate transitions ($y_{g,t} \neq y_{g,t-1}$) and silent internal reasoning spans receive elevated loss weights ($6\times$ and $4\times$, respectively) to sharpen turn-onset and barge-in muting precision. In diffusion-policy bridging, world and action conditioning inputs are randomly dropped with probability $0.10$--$0.35$ during optimization so a single checkpoint supports both unguided ($\gamma = 1.0$) and guided ($\gamma = 1.5$) inference.

\begin{table}[htbp]
  \centering
  \BenchmarkTableFont
  \caption{\textbf{Optimization hyperparameters for trainable bridges and specialist organs.} Frozen backbone weights receive zero parameter updates across all stages.}
  \label{tab:supp_optim}
  \begingroup
  \small
  \setlength{\tabcolsep}{4.5pt}
  \renewcommand{\arraystretch}{1.14}
  \begin{tabular}{@{}>{\raggedright\arraybackslash}p{0.31\linewidth}>{\raggedright\arraybackslash}p{0.65\linewidth}@{}}
  \toprule
  \textbf{Hyperparameter} & \textbf{Configuration} \\
  \midrule
  Optimizer & AdamW~\cite{loshchilov2017decoupled}, $(\beta_1, \beta_2) = (0.9, 0.95)$, $\epsilon = 10^{-8}$ \\
  Numerical precision & \texttt{BF16} compute with \texttt{FP32} master weights on trainable bridges and towers \\
  Peak learning rate & $1.0 \times 10^{-4}$ (\texttt{CrossLink}, vocalization gate, \texttt{Buffer S/P}), $1.0 \times 10^{-5}$ (boundary fine-tuning) \\
  Learning-rate schedule & Linear warmup followed by cosine decay to $10\%$ of peak learning rate \\
  Weight decay \& gradient clipping & Weight decay $0.01$--$0.10$ (zero on norms and gates), global $\ell_2$ clip $1.0$ \\
  Bridge initialization & Zero initialization on all target-injection matrices ($B_{\cdot} = 0, B_{P \to E} = 0$) \\
  Full-duplex symmetry \& gate weighting & $50\%$ random two-channel swap, $6\times$ onset/offset edge weight, $4\times$ silent-reasoning weight \\
  Classifier-free guidance dropout & $0.10$--$0.35$ conditioning dropout on world and action ports, inference $\gamma = 1.5$ \\
  \bottomrule
  \end{tabular}
  \endgroup
\end{table}

\subsection{Evaluation Metrics and Vocabulary Calibration}

\paragraph{Speech Recognition, Synthesis, and Real-Time Serving Metrics.}
Multilingual ASR reports Character Error Rate (CER $\downarrow$) for character-script languages (Mandarin and Cantonese) and Word Error Rate (WER $\downarrow$) for alphabetic languages under standard edit-distance normalization. Controllable TTS is scored without human cherry-picking by transcribing synthesized waveforms with an independent Whisper~\cite{radford2023robust} recognizer to compute strict round-trip CER ($\downarrow$), extracting $192$-dimensional speaker embeddings via CAM++~\cite{wang2023cam++} to measure cosine similarity (SIM $\uparrow$) against the reference prompt, and recording the fraction of utterances reaching natural end-of-frame termination within budget (EOF $\uparrow$). For full-duplex serving, steady-state tick real-time factor is defined as $\mathrm{RTF} = \tau_{\text{tick}} / \Delta T$ with $\Delta T = 120\text{\,ms}$, where $\mathrm{RTF} < 1.0$ certifies faster-than-real-time execution. Offline first-audible latency measures the elapsed window from user turn completion to the first synthesized PCM frame exceeding an RMS amplitude threshold of $0.003$.

\paragraph{Joint Variational ELBO, Subspace Perplexities, and Full-Vocabulary Leakage.}
To compare models that plan responses via intermediate text $T$ against direct audio-to-audio monoliths across different text tokenizers on $N_{\text{codec}}$ identical target \texttt{DuoCodec} tokens $A_{\text{asst}}$, we accumulate total unnormalized natural-log losses before dividing by $N_{\text{codec}}$:
\begin{equation}
\begin{gathered}
\mathcal{L}_{\text{ELBO}} = \frac{-\log P(T \mid A_{\text{user}}) - \log P(A_{\text{asst}} \mid T, A_{\text{user}})}{N_{\text{codec}}} \ge \frac{-\log P(A_{\text{asst}} \mid A_{\text{user}})}{N_{\text{codec}}}, \\
\mathrm{PPL}_{\text{ELBO}} = \exp\!\left(\mathcal{L}_{\text{ELBO}}\right), \qquad
\Delta\mathrm{NLL}_{\text{leak}} = \mathrm{NLL}_{74\text{k}} - \mathrm{NLL}_{5120}.
\end{gathered}
\label{eq:supp_elbo}
\end{equation}
Besides overall $5{,}120$-way codec perplexity, we separately evaluate coarse semantic perplexity $\mathrm{PPL}_{\text{sem}}$ normalized over the $1{,}024$ linguistic codes at phases $\{1, 2\}$ and fine acoustic perplexity $\mathrm{PPL}_{\text{aco}}$ normalized over the $4{,}096$ acoustic codes at phases $\{3, 4, 5\}$, together with probability-mass leakage $\Delta\mathrm{NLL}_{\text{leak}}$ across the full $74{,}752$-entry multimodal vocabulary.

\FloatBarrier
\section{Extended Experimental Results and Ablations}

\subsection{Multilingual ASR, Paralinguistics, and Spoken Tool Use}
\label{app:exp_mot}

Table~\ref{tab:supp_asr17_ser} reports the complete 17-subset multilingual and dialectal ASR breakdown alongside per-category emotion F1 on ESD~\cite{zhou2021seen} across 2-bit and 8-bit frozen-backbone quantization profiles. \texttt{Skydive Duo-27B} achieves consistently low recognition error across clean read speech, accented Mandarin, Cantonese, and European languages without unfreezing pretrained LLM weights, while the 12.5\,Hz grouped schedule in \texttt{Skydive Duo-27B-Fast} improves surprise recognition by $+15.50$ F1 points and reaches \texttt{4.30x} real-time throughput at 2-bit precision (\texttt{3.01x} at 8-bit). Table~\ref{tab:supp_fdb_tts} decomposes spoken tool invocation on Full-Duplex-Bench-v3~\cite{lin2026full} across three input routing modes and details controllable synthesis across four linguistic categories on our frozen 313B-MoE (\texttt{GLM-5.3-Flash}) anchor adapted for 4,800 steps, confirming 100\% natural completion (48/48 EOF) and 1.03\%--5.54\% strict CER across Mandarin, code-switched, expressive, and polyphonic prompts.

\begin{table}[htbp]
  \centering
  \BenchmarkTableFont
  \caption{\textbf{Per-subset multilingual ASR error rates ($\downarrow$) and per-emotion ESD F1 scores ($\uparrow$).} Mandarin and Cantonese subsets report CER (\%), and all remaining languages report WER (\%).}
  \label{tab:supp_asr17_ser}
  \begingroup
  \fontsize{8}{9.7}\selectfont
  \setlength{\tabcolsep}{3.2pt}
  \renewcommand{\arraystretch}{1.15}
  \begin{minipage}[t]{0.57\textwidth}
    \vspace{0pt}\centering
    \resizebox{\linewidth}{!}{%
    \begin{NiceTabular}{@{}lccc@{}}
    \CodeBefore
      \rowcolor{benchmarktype}{1}
    \Body
    \toprule
    \multicolumn{4}{@{}l}{\hspace{0.4em}\strut\textbf{(a) 17-Subset Multilingual ASR (CER / WER $\downarrow$)}} \\
    \textbf{Subset} & \textbf{27B} & \textbf{313B-MoE} & \textbf{Metric} \\
    \midrule
    FLEURS-ZH & \textbf{3.11\%} & 12.21\% & CER \\
    AISHELL-1 & \textbf{7.19\%} & 9.46\% & CER \\
    LibriSpeech-clean & \textbf{2.56\%} & 4.63\% & WER \\
    LibriSpeech-other & \textbf{4.98\%} & 10.10\% & WER \\
    FLEURS-EN & \textbf{4.00\%} & 52.89\% & WER \\
    FLEURS-YUE & \textbf{6.44\%} & 29.07\% & CER \\
    CommonVoice-YUE & \textbf{7.26\%} & 47.97\% & CER \\
    KeSpeech (450) & \textbf{12.49\%} & 17.78\% & CER \\
    MLS-German & \textbf{9.30\%} & 33.44\% & WER \\
    MLS-French & \textbf{7.25\%} & 33.77\% & WER \\
    FLEURS-DE / FR & \textbf{5.14} / \textbf{6.49\%} & 41.89 / 51.85\% & WER \\
    FLEURS-RU / NB & \textbf{8.79} / \textbf{17.51\%} & 77.15 / 69.97\% & WER \\
    FLEURS-AR / DA / HE & \textbf{23.3} / \textbf{26.9} / \textbf{56.0\%} & 86.5 / 75.8 / 83.1\% & WER \\
    \bottomrule
    \end{NiceTabular}%
    }
  \end{minipage}
  \hfill
  \begin{minipage}[t]{0.41\textwidth}
    \vspace{0pt}\centering
    \resizebox{\linewidth}{!}{%
    \begin{NiceTabular}{@{}lccc@{}}
    \CodeBefore
      \rowcolor{benchmarktype}{1}
      \rowcolor{benchmarkpurple}{8,9}
    \Body
    \toprule
    \multicolumn{4}{@{}l}{\hspace{0.4em}\strut\textbf{(b) Bilingual ESD Emotion Breakdown (F1 $\uparrow$) \& Speed}} \\
    \textbf{Emotion / Mode} & \BenchHead{27B\\(41.7\,Hz)} & \BenchHead{Fast\\(2-bit)} & \BenchHead{Fast\\(8-bit)} \\
    \midrule
    Angry (100) & \textbf{93.68\%} & 91.00\% & 88.54\% \\
    Happy (100) & \textbf{76.02\%} & 68.97\% & 68.24\% \\
    Neutral (100) & 93.72\% & \textbf{95.65\%} & 94.23\% \\
    Sad (100) & \textbf{96.08\%} & 92.59\% & 92.59\% \\
    Surprised (100) & 74.16\% & \textbf{89.66\%} & 85.05\% \\
    \midrule
    Overall Acc $\uparrow$ & 86.80\% & \textbf{88.20\%} & 86.40\% \\
    Macro-F1 $\uparrow$ & 86.73\% & \textbf{87.57\%} & 85.73\% \\
    Steady Speed $\uparrow$ & 1.14$\times$ & \textbf{4.30$\times$} & 3.01$\times$ \\
    Frame Latency $\downarrow$ & -- & \textbf{18.59\,ms} & 26.55\,ms \\
    \midrule
    Fast ASR ZH $\downarrow$ & \textbf{5.15\%} & 5.97\% & 5.76\% \\
    Fast ASR EN $\downarrow$ & \textbf{3.85\%} & 5.72\% & 5.94\% \\
    \bottomrule
    \end{NiceTabular}%
    }
  \end{minipage}
  \endgroup
\end{table}

\begin{table}[htbp]
  \centering
  \BenchmarkTableFont
  \caption{\textbf{Spoken tool-use decomposition on Full-Duplex-Bench-v3~\cite{lin2026full} and controllable synthesis breakdown.} All tool evaluations run without ground-truth transcript backfill.}
  \label{tab:supp_fdb_tts}
  \begingroup
  \fontsize{8}{9.7}\selectfont
  \setlength{\tabcolsep}{3.4pt}
  \renewcommand{\arraystretch}{1.15}
  \begin{minipage}[t]{0.53\textwidth}
    \vspace{0pt}\centering
    \resizebox{\linewidth}{!}{%
    \begin{NiceTabular}{@{}lccc@{}}
    \CodeBefore
      \rowcolor{benchmarktype}{1}
      \rowcolor{benchmarkpurple}{8}
    \Body
    \toprule
    \multicolumn{4}{@{}l}{\hspace{0.4em}\strut\textbf{(a) FDB-v3 Tool-Use Stages (27B-Fast, \% $\uparrow$)}} \\
    \textbf{Evaluation Metric} & \BenchHead{Online\\ASR} & \BenchHead{Audio\\Hist.} & \BenchHead{Direct\\Audio} \\
    \midrule
    Tool Invocation Attempt & 99.00\% & 97.00\% & \textbf{100.00\%} \\
    Exact Tool-Set Match & \textbf{94.00\%} & 89.00\% & 73.00\% \\
    Mean Tool Recall & 96.50\% & 95.83\% & \textbf{99.00\%} \\
    Strict Argument Acc & 74.54\% & \textbf{75.26\%} & 70.78\% \\
    Normalized Argument Acc & \textbf{79.17\%} & 77.44\% & 71.28\% \\
    Whole-Task Pass Rate & \textbf{55.00\%} & 49.00\% & 35.00\% \\
    \bottomrule
    \end{NiceTabular}%
    }
  \end{minipage}
  \hfill
  \begin{minipage}[t]{0.45\textwidth}
    \vspace{0pt}\centering
    \resizebox{\linewidth}{!}{%
    \begin{NiceTabular}{@{}lccc@{}}
    \CodeBefore
      \rowcolor{benchmarktype}{1}
      \rowcolor{benchmarkpurple}{7}
    \Body
    \toprule
    \multicolumn{4}{@{}l}{\hspace{0.4em}\strut\textbf{(b) Controllable TTS Categories (313B-MoE)}} \\
    \textbf{Prompt Category} & \textbf{Count} & \BenchHead{Strict\\CER $\downarrow$} & \textbf{EOF $\uparrow$} \\
    \midrule
    Mandarin Long-Form & 24 & 5.54\% & 24/24 \\
    ZH--EN Code-Switch & 8 & 5.16\% & 8/8 \\
    Expressive Dialogue & 12 & \textbf{1.03\%} & 12/12 \\
    Polyphonic Sentences & 4 & 2.50\% & 4/4 \\
    \midrule
    Full Suite Total & 48 & \textbf{4.77\%} & \textbf{48/48} \\
    \bottomrule
    \end{NiceTabular}%
    }
  \end{minipage}
  \endgroup
\end{table}

\FloatBarrier
\subsection{Generative Output Heads and Residual Codebook Capacity}
\label{app:exp_boundary}

Table~\ref{tab:supp_heads_rvq} expands Section~\ref{sec:exp_mot} across all eight controlled generative output heads trained from an identical 27B checkpoint for 800 updates, alongside a residual vector quantization (RVQ, $1{,}024$ entries per level) capacity sweep on continuous articulatory-pitch control parameters. Adding parameter capacity or iterative flow matching to phase-sensitive waveform or complex-STFT outputs still results in complete intelligibility collapse ($98.58\%\text{--}119.91\%$ CER) and negative speaker similarity, whereas factorizing phase through discrete \texttt{DuoCodec} tokens or higher-depth residual codebooks monotonically reduces control reconstruction error ($\mathrm{MAE}$ dropping from $0.0542$ at RVQ-4 to $0.0076$ at RVQ-32).

\begin{table}[htbp]
  \centering
  \BenchmarkTableFont
  \caption{\textbf{Complete eight-head generative output ablation and residual codebook capacity sweep.} Phase-invariant discrete representations converge reliably in CER ($\downarrow$) and speaker similarity (SIM $\uparrow$), whereas phase-sensitive heads collapse.}
  \label{tab:supp_heads_rvq}
  \begingroup
  \fontsize{8}{9.7}\selectfont
  \setlength{\tabcolsep}{3.2pt}
  \renewcommand{\arraystretch}{1.15}
  \begin{minipage}[t]{0.62\textwidth}
    \vspace{0pt}\centering
    \resizebox{\linewidth}{!}{%
    \begin{NiceTabular}{@{}lccccc@{}}
    \CodeBefore
      \rowcolor{benchmarktype}{1}
      \rowcolor{benchmarkpurple}{11}
    \Body
    \toprule
    \multicolumn{6}{@{}l}{\hspace{0.4em}\strut\textbf{(a) Controlled 8-Head Output Boundary Ablation}} \\
    \textbf{Generative Head} & \textbf{Extra} & \textbf{CER $\downarrow$} & \textbf{SIM $\uparrow$} & \textbf{EOF $\uparrow$} & \textbf{RTF $\downarrow$} \\
    \midrule
    Direct Linear Waveform & 10.3M & 100.00\% & $-0.083$ & 18.8\% & 3.44 \\
    Direct Complex ISTFT & 5.8M & 98.58\% & $-0.024$ & 12.5\% & 3.40 \\
    Causal Conv Waveform & 5.9M & 119.91\% & $-0.038$ & 12.5\% & 3.28 \\
    Flow-Matching Waveform & 25.4M & 101.42\% & $-0.053$ & 0.0\% & 3.41 \\
    Flow-Matching Complex STFT & 27.8M & 100.00\% & $-0.001$ & 81.2\% & 3.69 \\
    Semantic VQ + ISTFT & 9.3M & 44.55\% & $0.047$ & \textbf{87.5\%} & 3.65 \\
    Semantic VQ + Flow Matching & 28.4M & 100.00\% & $-0.014$ & 68.8\% & 3.63 \\
    Grouped 5-Token Depth Head & 31.0M & 42.18\% & \textbf{0.703} & \textbf{87.5\%} & \textbf{1.91} \\
    Interleaved \texttt{DuoCodec} & \textbf{0M} & \textbf{29.38\%} & 0.693 & 68.8\% & -- \\
    \bottomrule
    \end{NiceTabular}%
    }
  \end{minipage}
  \hfill
  \begin{minipage}[t]{0.36\textwidth}
    \vspace{0pt}\centering
    \resizebox{\linewidth}{!}{%
    \begin{NiceTabular}{@{}lcc@{}}
    \CodeBefore
      \rowcolor{benchmarktype}{1}
      \rowcolor{benchmarkpurple}{7,8}
    \Body
    \toprule
    \multicolumn{3}{@{}l}{\hspace{0.4em}\strut\textbf{(b) Residual Codebook Capacity}} \\
    \textbf{Quantizer} & \BenchHead{Control\\MAE $\downarrow$} & \BenchHead{ZH / EN\\Err $\downarrow$} \\
    \midrule
    Unquantized Oracle & 0.0000 & 22.4\% / 28.5\% \\
    RVQ-4 ($4{\times}1024$) & 0.0542 & 74.4\% / 96.6\% \\
    RVQ-6 ($6{\times}1024$) & -- & 60.3\% / 68.4\% \\
    RVQ-8 ($8{\times}1024$) & 0.0339 & 53.9\% / 57.7\% \\
    RVQ-16 ($16{\times}1024$) & 0.0184 & 38.5\% / \textbf{33.8\%} \\
    RVQ-32 ($32{\times}1024$) & \textbf{0.0076} & \textbf{37.7\%} / 42.5\% \\
    \midrule
    Log-Mel Reg.\ Ref. & -- & 48.6\% / 51.7\% \\
    Raw-Wav Reg.\ Ref. & -- & 100.0\% / 98.9\% \\
    \bottomrule
    \end{NiceTabular}%
    }
  \end{minipage}
  \endgroup
\end{table}

\FloatBarrier
\subsection{Full-Duplex Serving Scaling and Acoustic Robustness}
\label{app:exp_duplex}

Table~\ref{tab:supp_duplex_rtf_vol} details the serving scalability and acoustic robustness of symmetric four-stream \texttt{Duo}. Across single-session tensor parallelism ($\mathrm{TP} \in \{1, 2, 4, 8\}$) and concurrent eight-session batched execution up to $4\text{K}$ context length, the four-stream lockstep kernel maintains sub-unity real-time factors ($\mathrm{RTF} \le 0.903$, reaching $413.0$ audio tokens/s across dual four-way partitions). Under acoustic attenuation down to whisper-level input ($0.008$ RMS) and adversarial prompt interference, keeping the bidirectional $L_2 \leftrightarrow L_1$ bridge active preserves low recognition error and $100\%$ mid-utterance correction adoption without repetition loops.

\begin{table}[htbp]
  \centering
  \BenchmarkTableFont
  \caption{\textbf{Four-stream full-duplex kernel RTF scaling ($\downarrow$) and acoustic/control robustness.} All serving measurements evaluate full five-slot ($120\text{\,ms}$) lockstep ticks.}
  \label{tab:supp_duplex_rtf_vol}
  \begingroup
  \fontsize{8}{9.7}\selectfont
  \setlength{\tabcolsep}{3.2pt}
  \renewcommand{\arraystretch}{1.15}
  \begin{minipage}[t]{0.48\textwidth}
    \vspace{0pt}\centering
    \resizebox{\linewidth}{!}{%
    \begin{NiceTabular}{@{}lcc@{}}
    \CodeBefore
      \rowcolor{benchmarktype}{1}
      \rowcolor{benchmarkpurple}{6}
    \Body
    \toprule
    \multicolumn{3}{@{}l}{\hspace{0.4em}\strut\textbf{(a) Lockstep Serving \& Kernel Scaling}} \\
    \textbf{Execution Regime} & \BenchHead{Context /\\Batch} & \BenchHead{Tick\\RTF $\downarrow$} \\
    \midrule
    4-Stream Kernel ($\mathrm{TP}=1$) & $B{=}1$, ctx $128$ & 0.896 \\
    4-Stream Kernel ($\mathrm{TP}=2$) & $B{=}1$, ctx $128$ & 0.609 \\
    4-Stream Kernel ($\mathrm{TP}=4$) & $B{=}1$, ctx $128$ & 0.453 \\
    4-Stream Kernel ($\mathrm{TP}=8$) & $B{=}1$, ctx $128$ & \textbf{0.395} \\
    Batched Kernel ($\mathrm{TP}=8$) & $B{=}8$, ctx $128 / 2\text{K} / 4\text{K}$ & 0.853 / 0.878 / 0.903 \\
    Live Online Service & $B{=}1$, short / $8\text{K}$ ctx & 0.822 / 0.896 \\
    \bottomrule
    \end{NiceTabular}%
    }
  \end{minipage}
  \hfill
  \begin{minipage}[t]{0.50\textwidth}
    \vspace{0pt}\centering
    \resizebox{\linewidth}{!}{%
    \begin{NiceTabular}{@{}lcc@{}}
    \CodeBefore
      \rowcolor{benchmarktype}{1}
      \rowcolor{benchmarkpurple}{8}
    \Body
    \toprule
    \multicolumn{3}{@{}l}{\hspace{0.4em}\strut\textbf{(b) Loudness \& Cross-Stream Control}} \\
    \textbf{Diagnostic Condition} & \BenchHead{Pre-\\Align} & \BenchHead{Symmetric\\\texttt{Duo}} \\
    \midrule
    Normal Volume ($0.080$ RMS, ZH/EN $\downarrow$) & 32.88 / 55.00\% & \textbf{4.11} / \textbf{17.86\%} \\
    Quiet Volume ($0.020$ RMS, ZH/EN $\downarrow$) & 27.40 / 65.00\% & \textbf{4.11} / \textbf{15.71\%} \\
    Whisper Volume ($0.008$ RMS, ZH/EN $\downarrow$) & 15.75 / 51.43\% & \textbf{10.96} / \textbf{19.29\%} \\
    Perturbed Prompt ($L_2{\to}L_1$ Active $\downarrow$) & 62.33 / 77.14\% & \textbf{12.33} / \textbf{27.14\%} \\
    Perturbed Prompt ($L_2{\to}L_1$ Muted $\downarrow$) & 100.0 / 100.0\% & 100.0 / 100.0\% \\
    Mid-Turn Pivot / Clean EOS ($\uparrow$) & 100\% / 100\% & \textbf{100\%} / \textbf{100\%} \\
    \bottomrule
    \end{NiceTabular}%
    }
  \end{minipage}
  \endgroup
\end{table}

\FloatBarrier
\subsection{Codebook Subspace Decomposition, Emotional Continuation, and Heterogeneous Bridges}
\label{app:exp_harness}

Table~\ref{tab:supp_s2s_detail} decomposes the Section~\ref{sec:exp_harness} comparison into coarse semantic ($\mathrm{PPL}_{\text{sem}}$) and fine acoustic ($\mathrm{PPL}_{\text{aco}}$) codebooks, oracle-text acoustic rendering upper bounds, full-74k vocabulary leakage $\Delta\mathrm{NLL}_{\text{leak}}$, seven-emotion cross-utterance transfer on \texttt{EmoVoice-DB}~\cite{yang2025emovoice} (conditioning on a neutral same-speaker reference to synthesize seven unseen emotions), and source/bridge interventions ($\Delta\mathrm{NLL} = \mathrm{NLL}_{\text{intervened}} - \mathrm{NLL}_{\text{intact}}$) on our three-specialist heterogeneous circuit (1.7B recognizer + 27B LLM + 3B voice decoder). Two mechanisms stand out in this breakdown. \texttt{Chimera-130B}'s zero-text degradation stems primarily from fine-acoustic $\mathrm{PPL}_{\text{aco}}$ blow-up ($12.65\text{--}41.00$) when external speaker vectors are absent, whereas Skydive Duo lowers both $\mathrm{PPL}_{\text{sem}}$ and $\mathrm{PPL}_{\text{aco}}$ simultaneously over \texttt{EditX-3B} while narrowing the oracle-text acoustic gap against \texttt{Chimera-130B} to $0.019\text{--}0.051\text{\,nats}$. Meanwhile, heterogeneous three-specialist interventions yield positive $\Delta\mathrm{NLL}$ across speech inpainting ($+0.999$), TTS ($+0.677$), and S2S text planning ($+0.468$), while confirming that open-ended S2S codec generation ($-0.300$) benefits from bidirectional closed-loop coupling.

\begin{table}[htbp]
  \centering
  \BenchmarkTableFont
  \caption{\textbf{Subspace codebook decomposition, seven-emotion transfer, vocabulary calibration, and heterogeneous bridge interventions.} Lower PPL ($\downarrow$) and lower leakage ($\downarrow$) indicate stronger modeling, while positive $\Delta\mathrm{NLL}$ indicates beneficial source routing.}
  \label{tab:supp_s2s_detail}
  \begingroup
  \fontsize{8}{9.7}\selectfont
  \setlength{\tabcolsep}{3.2pt}
  \renewcommand{\arraystretch}{1.15}
  \begin{minipage}[t]{0.64\textwidth}
    \vspace{0pt}\centering
    \resizebox{\linewidth}{!}{%
    \begin{NiceTabular}{@{}lcccc@{}}
    \CodeBefore
      \rowcolor{benchmarktype}{1}
    \Body
    \toprule
    \multicolumn{5}{@{}l}{\hspace{0.4em}\strut\textbf{(a) Zero-Text Subspace ($\mathrm{PPL}_{\text{sem}} / \mathrm{PPL}_{\text{aco}}$ $\downarrow$) \& Oracle-Text PPL}} \\
    \textbf{Benchmark} & \BenchHead{Chimera\\-130B} & \BenchHead{EditX\\-3B} & \BenchHead{Duo\\(Ours)} & \BenchHead{Oracle-Text\\(Chimera / Duo)} \\
    \midrule
    \texttt{0-Text S2S} & 4.54 / 17.21 & 6.22 / 8.34 & \textbf{4.61 / 6.21} & \textbf{3.20} / 3.27 ($+0.019$\,nats) \\
    \texttt{Roll-EN 0-T} & 4.82 / 41.00 & 6.48 / 17.16 & \textbf{4.86 / 13.46} & \textbf{4.89} / 5.12 ($+0.046$\,nats) \\
    \texttt{Roll-ZH 0-T} & 5.24 / 22.70 & 6.51 / 12.86 & \textbf{5.45 / 11.36} & \textbf{5.41} / 5.69 ($+0.051$\,nats) \\
    \texttt{EmoVoice-7} & 3.02 / 12.65 & 3.66 / 8.27 & \textbf{3.19 / 7.11} & \textbf{3.71} / 3.83 ($+0.033$\,nats) \\
    \bottomrule
    \end{NiceTabular}%
    }
  \end{minipage}
  \hfill
  \begin{minipage}[t]{0.34\textwidth}
    \vspace{0pt}\centering
    \resizebox{\linewidth}{!}{%
    \begin{NiceTabular}{@{}lcc@{}}
    \CodeBefore
      \rowcolor{benchmarktype}{1}
      \rowcolor{benchmarkpurple}{6}
    \Body
    \toprule
    \multicolumn{3}{@{}l}{\hspace{0.4em}\strut\textbf{(b) Cross-Utterance 7-Emotion PPL ($\downarrow$)}} \\
    \textbf{Target Emotion} & \BenchHead{EditX\\-3B} & \BenchHead{Duo\\(Ours)} \\
    \midrule
    Neutral / Sad & 4.33 / 4.35 & \textbf{4.08} / \textbf{4.08} \\
    Angry / Happy & 4.55 / 4.65 & \textbf{4.24} / \textbf{4.33} \\
    Surprised / Fearful & 4.74 / 4.88 & \textbf{4.34} / \textbf{4.51} \\
    Disgusted / All-140 & 5.07 / 4.65 & \textbf{4.66} / \textbf{4.32} \\
    \bottomrule
    \end{NiceTabular}%
    }
  \end{minipage}
  \par\vspace{3pt}
  \resizebox{\linewidth}{!}{%
  \begin{NiceTabular}{@{}ll@{}}
  \CodeBefore
    \rowcolor{benchmarkpurple}{1}
  \Body
  \toprule
  \textbf{74k Vocabulary Leakage $\Delta\mathrm{NLL}_{\text{leak}}$ $\downarrow$:} \textbf{Duo $+0.027$\,nats} vs.\ Chimera-130B $+0.051\text{--}0.132$\,nats & \textbf{3-Expert $\Delta\mathrm{NLL}$:} Inpaint $+1.00$, TTS $+0.68$, Plan $+0.47$ \\
  \bottomrule
  \end{NiceTabular}%
  }
  \endgroup
\end{table}

\FloatBarrier
\subsection{Multi-Track Visual Catalysis Factors and Dual-View World-Action Interventions}
\label{app:exp_crossmodal}

Table~\ref{tab:supp_vis_wanpi} presents the ten-arm factor ablation on multi-track visual catalysis ($V_{\text{Seg}} \leftrightarrow \text{Frozen 27B} \leftrightarrow V_{\text{Depth}}$ across pretrained warm-started and cold-initialized vision towers under five partial text-supervision schedules) alongside dual-camera (\texttt{Agent} + \texttt{Wrist} views) conditioning interventions on the frozen \texttt{Wan2.1} $\leftrightarrow$ $\pi_{0.5}$ circuit. Even when all text supervision is shut off mid-training (\emph{Bidirectional $\to$ Mid-Off}), catalyzed segmentation captioning retains $0.83$ F1 on both warm and cold towers, while depth-only text supervision (\emph{Depth-Only Hub}) lifts segmentation captioning from $0.00$ to $0.65$ F1 (warm) and $0.33$ F1 (cold) without a single paired segmentation-text example. On dual-view robotic video prediction, replacing, negating, or dropping action trajectories degrades joint PSNR by $4.32\text{--}5.64\text{\,dB}$ across both viewpoints, confirming fine-grained causal coupling across the latent buffer ports.

\begin{table}[htbp]
  \centering
  \BenchmarkTableFont
  \caption{\textbf{Ten-arm partial text-supervision visual catalysis study and dual-view world-model conditioning interventions.} All language and video-diffusion anchors remain frozen, and the $\pi_{0.5}$ VLA policy anchor remains 100\% frozen.}
  \label{tab:supp_vis_wanpi}
  \begingroup
  \fontsize{8}{9.7}\selectfont
  \setlength{\tabcolsep}{3.0pt}
  \renewcommand{\arraystretch}{1.15}
  \begin{minipage}[t]{0.50\textwidth}
    \vspace{0pt}\centering
    \resizebox{\linewidth}{!}{%
    \begin{NiceTabular}{@{}lccc@{}}
    \CodeBefore
      \rowcolor{benchmarktype}{1}
      \rowcolor{benchmarkpurple}{5}
    \Body
    \toprule
    \multicolumn{4}{@{}l}{\hspace{0.4em}\strut\textbf{(a) Multi-Track Visual Catalysis (Warm / Cold Init)}} \\
    \textbf{Text-Hub Supervision} & \BenchHead{Seg\\F1 $\uparrow$} & \BenchHead{12F\\mIoU $\uparrow$} & \BenchHead{12F\\dMAE $\downarrow$} \\
    \midrule
    No Text Supervision & 0.00 / 0.00 & 0.268 / 0.284 & 0.147 / 0.155 \\
    Seg-Only Text ($V_{\text{Seg}}{\to}L$) & \textbf{0.95} / 0.83 & \textbf{0.286} / 0.274 & 0.148 / \textbf{0.150} \\
    Depth-Only ($V_{\text{Depth}}{\to}L$, 0-Shot) & 0.65 / 0.33 & 0.275 / 0.272 & \textbf{0.145} / 0.154 \\
    Bidirectional Text Hub & 0.83 / \textbf{0.90} & 0.275 / 0.277 & 0.148 / 0.155 \\
    Bidirectional $\to$ Mid-Off & 0.83 / 0.83 & 0.282 / 0.274 & 0.152 / 0.152 \\
    \bottomrule
    \end{NiceTabular}%
    }
  \end{minipage}
  \hfill
  \begin{minipage}[t]{0.48\textwidth}
    \vspace{0pt}\centering
    \resizebox{\linewidth}{!}{%
    \begin{NiceTabular}{@{}lccc@{}}
    \CodeBefore
      \rowcolor{benchmarktype}{1}
      \rowcolor{benchmarkpurple}{8}
    \Body
    \toprule
    \multicolumn{4}{@{}l}{\hspace{0.4em}\strut\textbf{(b) Dual-View World Synthesis (\texttt{Wan2.1} $\leftrightarrow$ $\pi_{0.5}$)}} \\
    \textbf{Conditioning Intervention} & \BenchHead{Flow\\MSE $\downarrow$} & \BenchHead{Agent\\PSNR $\uparrow$} & \BenchHead{Wrist / Joint\\PSNR $\uparrow$} \\
    \midrule
    Copy-First Frame Baseline & -- & -- & -- / 16.49\,dB \\
    Negated Action Trajectory & 0.0539 & 17.56 & 13.75 / 15.25\,dB \\
    Mismatched Action Cond. & 0.0534 & 16.56 & 14.73 / 15.55\,dB \\
    Dropped Action Cond. & 0.0354 & 18.47 & 15.25 / 16.57\,dB \\
    Swapped $\pi_{0.5}$ Policy Latents & 0.0308 & 24.48 & 18.39 / 20.44\,dB \\
    \textbf{Matched Bridged (+CFG)} & \textbf{0.0306} & \textbf{25.53} & \textbf{18.69} / \textbf{21.13\,dB} \\
    \bottomrule
    \end{NiceTabular}%
    }
  \end{minipage}
  \endgroup
\end{table}

\end{document}